%% file: main.tex
\documentclass[11pt]{article}

\usepackage[preprint]{acl}

\usepackage{times}
\usepackage{latexsym}
\usepackage[T1]{fontenc}
\usepackage[utf8]{inputenc}
\usepackage{microtype}
\usepackage{inconsolata}
\usepackage{graphicx}
\usepackage{enumitem}

\usepackage{amsmath,amssymb}
\usepackage{booktabs}
\usepackage{multirow}
\usepackage{tabularx}
\usepackage{placeins}
\usepackage{balance}
\usepackage{float}
\usepackage{xspace}
\usepackage{listings}
\usepackage[most]{tcolorbox}
\definecolor{dartgreen}{RGB}{47,93,78}
\tcbset{promptstyle/.style={
    colback=gray!5!white, colframe=dartgreen,
    fontupper=\fontsize{9}{10.4}\selectfont\ttfamily, width=\linewidth,
    fonttitle=\small\bfseries,
    boxrule=0.6pt, boxsep=2pt, left=4pt, right=4pt, top=3pt, bottom=3pt,
    before skip=0pt, after skip=2pt}}

\lstnewenvironment{promptbox}{\lstset{basicstyle=\ttfamily\footnotesize,breaklines=true,
  breakindent=0pt,columns=fullflexible,keepspaces=true,upquote=true,
  xleftmargin=0pt,aboveskip=4pt,belowskip=2pt}}{}

\graphicspath{{figures/}}

\newcommand{\competitive}{competitive\xspace}

\newcommand{\tOne}{\textsc{Irrelevant}\xspace}
\newcommand{\tTwo}{\textsc{Related}\xspace}
\newcommand{\tThree}{\textsc{Competitive}\xspace}
\newcommand{\worstenv}{\textsc{WorstEnv}\xspace}

\title{Learning Robust Long-Context Reasoning \\
from Competitive Evidence}

\author{Peijun Qing\textsuperscript{1}\thanks{Corresponding author.
    \href{mailto:peijun.qing.gr@dartmouth.edu}{peijun.qing.gr@dartmouth.edu}} \quad
  Youbo Lei\textsuperscript{2} \quad
  Dong Yang\textsuperscript{3} \quad
  Soroush Vosoughi\textsuperscript{1} \\
  \textsuperscript{1}Dartmouth College \quad
  \textsuperscript{2}Independent Researcher \quad
  \textsuperscript{3}City University of Hong Kong}

\begin{document}
\maketitle

\input{sections/abstract}
\input{sections/introduction}

\input{sections/related_work}
\input{sections/problem_formulation}

\input{sections/rq1_diagnostic}

\input{sections/experimental_framework}
\input{sections/rq2_training}
\input{sections/rq3_transfer}
\input{sections/rq4_scaling}

\input{sections/rq5_dose}

\input{sections/conclusion}

\input{sections/limitations}

\input{sections/references}
\clearpage
\appendix
\raggedbottom

\setcounter{topnumber}{4}
\setcounter{dbltopnumber}{4}
\setlength{\floatsep}{8pt plus 2pt minus 2pt}
\setlength{\dblfloatsep}{8pt plus 2pt minus 2pt}
\setlength{\textfloatsep}{10pt plus 2pt minus 2pt}
\setlength{\dbltextfloatsep}{10pt plus 2pt minus 2pt}
\setlength{\intextsep}{8pt plus 2pt minus 2pt}
\makeatletter
\setlength{\@fptop}{0pt}
\setlength{\@fpsep}{10pt plus 2pt}
\setlength{\@dblfptop}{0pt}
\setlength{\@dblfpsep}{10pt plus 2pt}
\makeatother

\input{sections/appendix_related_work}

\input{sections/appendix_theory}
\input{sections/appendix_training}
\input{sections/appendix_data}

\input{sections/appendix_full_results}
\input{sections/appendix_supplementary_experiments}

\onecolumn
\nobalance
\input{sections/appendix_prompts}

\end{document}

%% file: sections/abstract.tex
\begin{abstract}

Advances in attention mechanisms and systems optimization have enabled million-token
context windows, yet the length a model can use reliably remains far shorter than the
length it can accept. Efforts to close this gap mainly scale training sequence length or
the number of question--answer instances, leaving the evidence surrounding each question
largely unexamined. We identify an independent source of difficulty: \emph{evidence
competition}, in which non-gold passages support plausible but ultimately invalid
reasoning paths. In a paired benchmark that fixes the question, answer, gold evidence and
its position, context length, and filler, replacing source-dataset distractors with
validated competitive passages lowers accuracy by 6.4--17.3 percentage points across
three models and contexts from 8K to 64K tokens. We then ask whether competitive evidence
also provides useful training signal. Fine-tuning on identical QA instances rendered in
competitive environments improves contested-input accuracy by 3.3--10.4 points in all 12
model--length comparisons, while largely preserving performance on easier inputs. These
gains transfer to unseen distractors, both retrieved and generated by an independent
pipeline. Additional competitive environments per instance remain beneficial as the
number of instances grows, and under a matched budget, competitive supervision
outperforms a mixture of easier environments. Effective long-context use thus depends not
only on how much context a model sees, but on which plausible noise it learns to
reject.
Code is available at \url{https://github.com/peijunallin/competitive-evidence}.

\end{abstract}

%% file: sections/introduction.tex
\section{Introduction}
\label{sec:introduction}

\begin{figure}[t]
\centering
\includegraphics[width=\columnwidth]{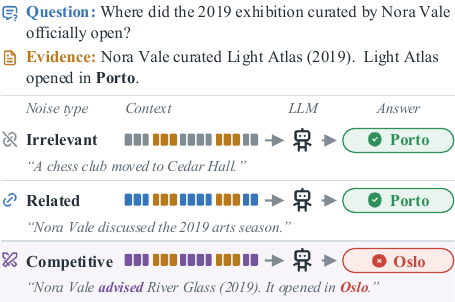}
\caption{\textbf{Evidence competition can overturn an otherwise stable answer.}
With the question and gold evidence fixed, Irrelevant and Related passages preserve the
correct answer, whereas a plausible but invalid Competitive passage induces an
incorrect alternative.}
\label{fig:teaser-competitive-flip}
\end{figure}

Context windows of language models now extend to a million tokens
\citep{gemini2024gemini15,ding2024longrope}, yet the length a model
can use reliably remains far shorter than the length it can accept. Models fail when
relevant evidence sits in an unfavorable position, when retrieval omits a needed document
\citep{karpukhin2020dpr},
or when surrounding documents support a tempting alternative even though the gold evidence
is present \citep{liu2023lost,hseih2024ruler,bai2024longbenchv2}.
Even short inputs can become harder when they include irrelevant details or
answer-preserving adversarial sentences \citep{shi2023distracted,jia2017adversarial}.
Long-context post-training has responded mainly by extending training sequences, synthesizing more
questions, or adding reasoning supervision
\citep{gao2025nextlong,shen2025qwenlong,wang2025loongrl,chen2026longrlvr,lv2026golongrl,qing2026clusterr1}.

These methods scale how much context and how many questions a model sees, implicitly
treating length as the main axis of difficulty; they rarely control the evidence that
surrounds a fixed question.

We isolate that evidence through a paired comparison
(Figure~\ref{fig:teaser-competitive-flip}). For each multi-hop question, we hold fixed the
answer, gold passages and their positions, total context length, and filler
passage-for-passage, and change only a small contested block. The block holds
\emph{irrelevant} passages, \emph{related} source-dataset distractors, or
\emph{competitive} passages: locally coherent evidence that answers a nearby question but
fails at a task-decisive relation, entity, time, or comparison. Replacing related with
competitive passages lowers accuracy by 6.4--17.3 points in every cell across three
models and contexts from 8K to 64K tokens, and 42--47 percent of the variance in
correctness comes from changing the evidence around a fixed question rather than from
changing the question (\S\ref{sec:pilot}). Contexts of the same length can therefore pose
very different reasoning problems.

We call this source of difficulty \emph{evidence competition}. A competitive passage is
defined by where it fails rather than by how similar it looks: it offers a nearby partial
explanation that must be rejected at exactly the constraint the question uses to
discriminate. It is thus more structured than random filler and more task-specific than a
hard negative selected by lexical or embedding similarity. Multi-hop QA serves as a
controlled instrument, because its annotated evidence chains let us construct such
alternatives while leaving the question, answer, and gold evidence unchanged. Compositional questions can still admit single-passage shortcuts
\citep{min2019compositional}, so the diagnostic measures how answers change when
the non-gold evidence is varied for the same question.

The diagnostic raises a data-composition question: can the same difficulty also serve as
useful training diversity? We fine-tune models on identical QA instances rendered in
Irrelevant, Related, or Competitive environments, keeping the architecture, objective,
optimizer, and update budget fixed. The recipes differ only in the surrounding evidence
and the teacher response it elicits, so the study evaluates training-data composition
rather than a new learning algorithm.

Four research questions follow. RQ1 (\S\ref{sec:rq2}) asks how the training environment
shapes robustness: Competitive training outperforms Related training on contested inputs
in all 12 model--length cells by 3.3--10.4 points while largely preserving accuracy on
easier inputs. RQ2 (\S\ref{sec:rq3}) asks whether this transfers beyond our pipeline: on
QA-k1000, the gain grows with the density of retrieved distractors, and Competitive
training is the strongest recipe at every dose of externally written competitors. RQ3
(\S\ref{sec:rq4}) varies the number of QA instances $N$ and environments per instance
$K$, and finds that additional environments remain useful as $N$ grows. RQ4
(\S\ref{sec:rq5}) fixes the training budget and finds that concentrating it on
competitive evidence yields stronger contested-input robustness than an equal mixture of
environments. Our contributions are threefold:
\begin{itemize}
    \item \textbf{A controlled finding.} We isolate evidence competition from context
    length, position, and filler, and show a persistent 6.4--17.3 point accuracy penalty
    from 8K to 64K tokens.
    \item \textbf{A matched training-data study.} Presenting fixed QA instances in
    competitive environments improves contested-input robustness without a new architecture
    or objective, and the gain transfers to unseen distractors from an independent benchmark.
    \item \textbf{A data-diversity axis.} Environment diversity complements instance
    diversity, and under a fixed budget the dose of competitive supervision matters more
    than broader coverage of easier environments.
\end{itemize}
Long-context data should therefore be characterized not only by how many tokens it
contains, but by which plausible alternatives those tokens ask a model to reject.

%% file: sections/related_work.tex
\section{Related Work}
\label{sec:related}

\paragraph{Long-context evaluation and post-training.}
Longformer and Big Bird use sparse attention to make longer inputs tractable
\citep{beltagy2020longformer,zaheer2020bigbird}. LongBench, LongBench-v2, RULER, and position-controlled evaluations measure retrieval and
reasoning over extended inputs and show that usable context can fall short of nominal
window size \citep{bai2023longbench,bai2024longbenchv2,hseih2024ruler,liu2023lost}.
$\infty$Bench extends evaluation beyond 100K tokens \citep{zhang2024infinitebench},
and HELMET shows that success on synthetic retrieval tasks can be a poor predictor of
downstream performance \citep{yen2025helmet}. Post-training methods address this gap by synthesizing long documents and questions,
distilling grounded reasoning, or optimizing verifiable long-context rewards
\citep{gao2025nextlong,shen2025qwenlong,wang2025loongrl,chen2026longrlvr,lv2026golongrl,li2026proxycot}. TAG selects memory at different granularities for multi-hop QA
\citep{qing2026tag}, and UtilMem tests interference from similar distractors in long conversations \citep{qing2026utilmem}. Our study holds the QA instance and length fixed and instead varies the non-gold evidence environment, isolating a complementary source of difficulty and supervision.

\paragraph{Distractors and competitive evidence.} Retrieval-augmented QA conditions answer generation on candidate passages
\citep{lewis2020rag,izacard2021fid}. Hard negatives improve retrieval training, and recent long-context work uses retrieved,
plausible, counterfactual, or semantically similar distractors to construct training data
or diagnose reasoning failures
\citep{xiong2021ance,gao2025nextlong,bhuiya2024plausible,yun2026critqa,wan2026fano,gao2026firstdrop}.
In open-domain QA, \citet{yoran2024robust} fine-tune on a mix of relevant and
irrelevant retrieved contexts to improve retrieval robustness. \citet{longpre2021conflicts}
use entity substitutions to study conflict between contextual evidence and knowledge
stored in model parameters. \citet{jiang2019shortcuts} construct answer-preserving adversarial documents
for HotpotQA to challenge word-matching shortcuts.
We focus on answer-preserving \emph{competitive evidence}: passages that form a coherent
partial alternative but violate a named task-decisive constraint. Paired construction
separates this structure from semantic relatedness and length, while external evaluation
tests transfer to distractors not produced by our pipeline. Appendix~\ref{app:related-work}
provides a fuller comparison with robustness objectives, targeted augmentation, and
hard-example curricula.

%% file: sections/problem_formulation.tex
\section{Problem Formulation}
\label{sec:formulation}

\subsection{Separating a QA instance from its evidence environment}

We distinguish a QA instance from the context in which it is answered. A \emph{QA
instance} is
\begin{equation}
    s=(q,G,a),
    \label{eq:qa-instance}
\end{equation}
where $q$ is a question, $G$ is a sufficient set of gold passages, and $a$ is the
unique reference answer. An \emph{evidence environment} $e$ specifies the non-gold
passages $D_e$ and a rendering policy. Together they produce
\begin{equation}
    x(s,e)=\operatorname{Compose}(q,G,D_e;L,\pi),
    \label{eq:environment}
\end{equation}
where $L$ is the context-length budget and $\pi$ fixes the gold-passage positions. The
instance determines the required inference; the environment determines which alternative
evidence the model must reject while making that inference.

We consider only evidence environments in the answer-preserving set
\begin{equation}
    \mathcal E(s)=
    \left\{e:\operatorname{Ans}\!\left(q,G\cup D_e\right)=a\right\}.
    \label{eq:answer-preserving-set}
\end{equation}
Operationally, membership requires three conditions: $G$ remains sufficient for $a$;
$D_e$ does not establish a different valid answer; and the combined context does not
make the question ambiguous. Section~\ref{ssec:controlled-environments} describes how
these conditions are enforced in the controlled diagnostic.

\subsection{Evidence competition}

\begin{figure}[t]
\centering
\includegraphics[width=\linewidth]{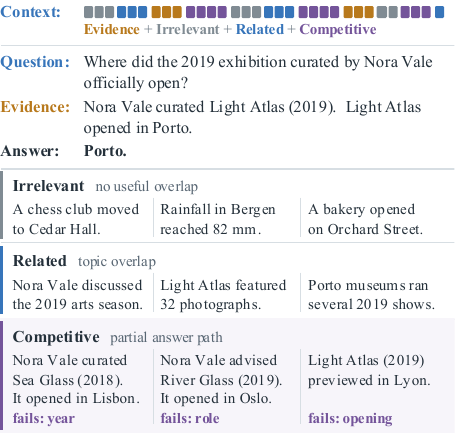}
\caption{\textbf{Three non-gold evidence environments around one fixed QA instance.}
Each card is a separate schematic passage. }
\label{fig:environment-examples}
\end{figure}

Let $\Phi(q)$ be the constraints that a valid reasoning path for $q$ must satisfy, such as
entity identity, relation direction, time, comparison role, or a bridge between hops. The
three environments differ in how their non-gold passages $D_e$ relate to $\Phi(q)$
(Figure~\ref{fig:environment-examples}):
\begin{itemize}[nosep,leftmargin=*]
    \item \textbf{Irrelevant.} $D_e$ has little task-specific overlap with $q$ and
    supports no answer path.
    \item \textbf{Related.} $D_e$ consists of source-dataset distractors that share topics
    or entities with $q$ but do not combine into a coherent alternative path.
    \item \textbf{Competitive.} $D_e$ answers a nearby question $q'$ that agrees with $q$
    on every constraint outside a small decisive subset $\Phi^\star\subset\Phi(q)$, which
    $q'$ replaces with incompatible alternatives; $D_e$ alone does not answer $q$.
\end{itemize}
A competitor is therefore defined by where it fails rather than by how similar it looks:
it supports a nearby partial explanation that breaks exactly at the constraints the
question uses to discriminate. The definition maps directly onto our construction
(\S\ref{ssec:controlled-environments}), which obtains $q'$ by replacing two constraints of
$q$ and uses two validation gates to check its two halves: $D_e$ answers $q'$, and $D_e$
does not answer $q$. Appendix~\ref{app:theory} gives a stylized account of why such
environments neutralize surface cues that suffice in the other two.

\begin{figure*}[t]
\centering
\includegraphics[width=\textwidth]{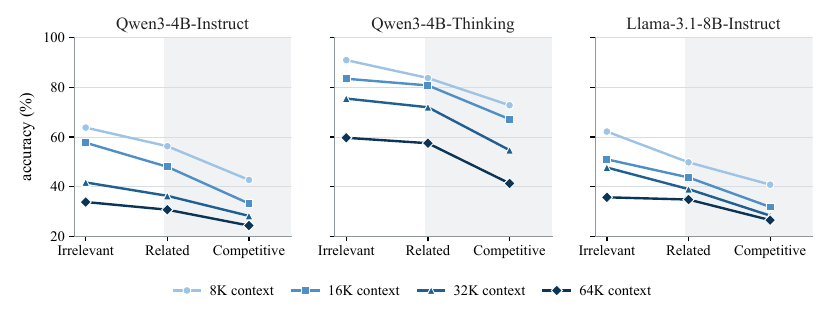}
\caption{\textbf{Evidence competition produces a consistent accuracy penalty at
matched context length.} Each panel shows one model, and each line fixes the context
length while moving from Irrelevant to Competitive evidence.}
\label{fig:rq1-diagnostic}
\end{figure*}

\subsection{Environment-resolved evaluation}
\label{ssec:environment-resolved}

Let $c_\theta(s,e)\in\{0,1\}$ indicate whether $f_\theta$ answers instance $s$ correctly
in environment $e$ under the matching rule of \S\ref{ssec:evaluation}, and let
$\mathrm{Acc}_e(\theta)=\frac{1}{n}\sum_{i=1}^{n}c_\theta(s_i,e)$. All quantities are
computed within one length bucket, which we leave implicit. Because the environments
differ in difficulty by design, we report accuracy per environment rather than pooled,
and use the pairing to measure the cost of competition directly:
\begin{equation}
    \Delta_{\mathrm{EC}}(\theta)
    =\mathrm{Acc}_{\mathrm{Comp}}(\theta)-\mathrm{Acc}_{\mathrm{Rel}}(\theta),
    \label{eq:competition-change}
\end{equation}
so negative values denote accuracy lost when related distractors are replaced by
competitors at matched length and gold placement. We also report all-environment accuracy,
\begin{equation}
    \operatorname{AllEnvAcc}(\theta)
    =\frac{1}{n}\sum_{i=1}^{n}\prod_{e}c_\theta(s_i,e),
    \label{eq:all-environment}
\end{equation}
with $e$ ranging over the three environments, which credits an instance only if it is
answered in all of them.

\paragraph{Separating instance and environment variation.}
Pairing also separates two sources of error that independent questions conflate. With
$\ell=1-c_\theta$, the law of total variance gives
\begin{equation}
\begin{split}
\operatorname{Var}_{s,e}[\ell]
={}&\underbrace{\operatorname{Var}_{s}\!\left(\mathbb E_e[\ell\mid s]\right)}_{\text{between instances}}\\
&+\underbrace{\mathbb E_s\!\left[\operatorname{Var}_{e}(\ell\mid s)\right]}_{\text{within instance}}.
\end{split}
\label{eq:variance-decomposition}
\end{equation}
The first term reflects that some questions are harder than others; the second reflects
that the \emph{same} question is answered in one environment and missed in another. The
identity is generic, but because every instance is rendered in all three environments,
both terms are directly estimable here. We use the within-instance share to measure how
much error the environment causes (\S\ref{sec:pilot}) and how much of it training removes
(\S\ref{sec:rq2}); it is also the component that additional environments per instance
are meant to reduce (\S\ref{sec:rq4}).

%% file: sections/rq1_diagnostic.tex
\section{A Controlled Diagnostic of Evidence Competition}
\label{sec:pilot}

We first ask whether evidence competition changes long-context difficulty after the QA
instance and context length are held fixed. Multi-hop QA provides a useful
testbed because its annotated support chain lets us modify the surrounding evidence
without changing what must be inferred.

\subsection{Constructing the controlled comparison}
\label{ssec:controlled-environments}

The diagnostic contains 600 development questions, 200 each from HotpotQA, MuSiQue, and
2WikiMultiHopQA \citep{yang2018hotpotqa,trivedi2022musique,ho2020twowiki}, each rendered
in all three environments at four length buckets (8K, 16K, 32K, 64K), for
$600\times4\times3=7{,}200$ examples. Within each question--length group, the
environments share the question, answer, gold passages and positions, and filler
passage-for-passage. Only a token-matched contested block changes, holding low-relevance
passages, source-dataset distractors, or validated competitors. Median total length
differs by at most 15 tokens across environments in every bucket, and automated checks
cover alignment, bucket membership, shared filler, block type and size, gold depth,
answer preservation, and train--test leakage.

Competitors come from \emph{constrained question editing} rather than free-form
distractor writing. A generator extracts the answer-determining constraints of $q$,
replaces two with incompatible alternatives to form $q'$, and writes a short, explicitly
fictional passage that answers $q'$. Two gates then screen each candidate: it is rejected
unless two independent attempts to answer $q$ from it alone both abstain, and discarded
as filler unless one attempt to answer $q'$ succeeds. The asymmetry is deliberate:
strict on answer preservation, lenient on competitor strength.

Benchmark and training competitors use different generators over disjoint question
splits: Qwen3-235B-A22B-Instruct-2507 on development splits for the benchmark, and
DeepSeek-V4.1-Flash, with its own gates, on training splits for \S\ref{sec:framework}.
No trained model therefore sees a competitor from the test generator. Appendices~\ref{app:data} and~\ref{app:prompts} give the full pipeline,
validation protocol, and prompts.

\subsection{Pilot result: difficulty beyond length}

Replacing Related with Competitive evidence lowers accuracy in every model--length cell,
by 6.4--17.3 points (Figure~\ref{fig:rq1-diagnostic}). The drop exceeds the
Irrelevant$\rightarrow$Related drop in 11 of 12 cells, so topical overlap alone does not
explain it. Averaged over models, the penalty is 11.2, 13.4, 12.0, and 10.3 points at
8K, 16K, 32K, and 64K. The diagnostic also finds a 12.1--22.9-point penalty on
Qwen3-30B-A3B-Instruct-2507 (Appendix~\ref{app:rebuttal-large}). Additional
human audits of benchmark failures and training-side competitors are reported in
Appendix~\ref{app:rebuttal-audit}.

The pairing also attributes error to the evidence rather than the question. The
within-instance term of Equation~\ref{eq:variance-decomposition} accounts for 42.2, 42.0,
and 46.8 percent of loss variance for Qwen3-4B-Instruct, Qwen3-4B-Thinking, and
Llama-3.1-8B-Instruct: nearly half the variation in correctness comes from changing the
evidence around a fixed question.

The conclusion is deliberately narrow: token count does not fully characterize
long-context difficulty. Contexts with the same instance, gold placement, and length can
differ sharply depending on whether the non-gold evidence forms a plausible alternative
path. This raises the question studied next: does the evidence environment around fixed
instances also shape the robustness learned in post-training?

%% file: sections/experimental_framework.tex
\section{Training-Data Recipes with Competitive Evidence}
\label{sec:framework}

The diagnostic motivates a simple data-composition question: if competitive evidence
reveals a failure that length-matched Related evidence does not, should long-context
post-training examples contain such competition? We study this question through
controlled training-data recipes. The supervised objective and optimizer remain unchanged.

\subsection{Environment-conditioned training data}
\label{ssec:environment-sft}

Each recipe keeps a QA instance $(q,G,a)$ fixed and changes only the evidence environment
around it. Re-rendering an instance with a new competitor, failed constraint, placement,
and filler therefore adds a new alternative path to reject rather than a new question;
\S\ref{sec:rq4} tests whether such environments remain useful as the number of instances
grows.

The primary comparison uses 5,276 QA instances from the training splits of HotpotQA,
MuSiQue, and 2WikiMultiHopQA \citep{yang2018hotpotqa,trivedi2022musique,ho2020twowiki},
each rendered in all three environments from 16K to 32K tokens, giving one matched dataset
per recipe. DeepSeek-V4.1-Flash answers each rendered context under a shared prompt, and
we keep only correct, well-formed responses (Appendix~\ref{app:training}). Each recipe
thus varies an \emph{environment-conditioned supervision package}, the context together
with the teacher response it elicits.

\subsection{Experimental settings}
\label{ssec:evaluation}

\paragraph{Models and controls.}
We fine-tune Qwen3-4B-Instruct-2507, Qwen3-4B-Thinking-2507
\citep{yang2025qwen3}, and Llama-3.1-8B-Instruct
\citep{grattafiori2024llama} for one epoch under each recipe, holding fixed the QA instances,
example count, length distribution, teacher, prompt, optimizer, schedule, and maximum
sequence length (Appendix~\ref{app:training}). The comparison therefore isolates the
supervision associated with different evidence environments rather than model
architecture or training budget.

\paragraph{Evaluation.}
Every checkpoint is evaluated on the controlled benchmark of \S\ref{sec:pilot} at all four
lengths, and on QA-k1000 \citep{gao2026firstdrop}, which pairs Natural Questions
\citep{kwiatkowski2019natural}, PopQA \citep{mallen2023popqa},
and TriviaQA \citep{joshi2017triviaqa} questions with BM25-retrieved Wikipedia
passages \citep{robertson2009bm25} and with competitors written
by its own authors (\S\ref{sec:rq3}). A prediction is correct if its normalized final
answer matches a reference by bidirectional substring or token-level F1 $\geq 0.75$, and
each question contributes one binary outcome. Controlled-benchmark comparisons are paired
by instance, and results are reported by model, environment, and context length, so that
aggregation does not obscure where a recipe helps or hurts.

%% file: sections/rq2_training.tex
\begin{figure*}[t]
\centering
\includegraphics[width=\textwidth]{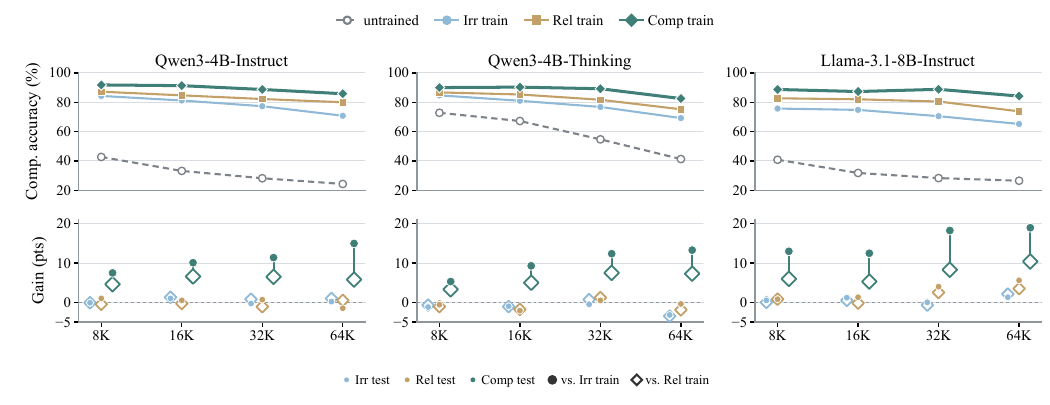}
\caption{\textbf{Competitive supervision yields length-resolved, environment-specific
robustness.} \emph{Top:} accuracy on the Competitive test environment at each context
length. Competitive training is strongest for every model and length, while all three SFT
arms improve substantially over the untrained base. \enspace\emph{Bottom:} Colors denote the Irrelevant, Related,
and Competitive test environments. Vertical segments pair the two training contrasts on Competitive inputs; they are not uncertainty intervals. Every point evaluates the
same 600 questions.}
\label{fig:rq2-training-length}
\end{figure*}

\section{RQ1: How Does the Training Environment Shape Robustness?}
\label{sec:rq2}

\paragraph{Setting.}
We ask whether robustness depends on the evidence structures represented during
post-training. For each base model, we fine-tune on the same 5,276 QA instances rendered
in Irrelevant, Related, or Competitive environments, while matching QA identities,
context-length distribution, teacher, optimizer, and update budget across recipes.

\paragraph{Competitive training improves contested-input robustness while preserving
performance on easier environments.}
Figure~\ref{fig:rq2-training-length} shows that Competitive training is strongest on
Competitive inputs in all 12 model--length cells, exceeding Related training by
3.3--10.4 points and Irrelevant training by 5.3--19.0 points across both in-range and
transfer lengths. On Irrelevant and Related inputs, differences are much smaller
($-3.5$ to $+5.6$ points), indicating that the gains concentrate on rejecting plausible
alternative paths without materially degrading performance on easier contexts; full
length-resolved matrices and aggregate robustness results appear in
Appendix~\ref{app:rq1-results}. On Qwen3-4B-Instruct, Competitive training retains a 5.5--9.0-point lead over
Related training after matching teacher-response lengths
(Appendix~\ref{app:rebuttal-length}). Repeated decoding of the original checkpoints
checks evaluation variability (Appendix~\ref{app:rebuttal-decoding}). Across all three
base models, Competitive training also reduces verbatim competitor-derived errors by
4.5--6.9 points relative to Related training (Appendix~\ref{app:rebuttal-errors}).

\paragraph{Takeaway.}
Under a matched environment-conditioned SFT recipe, generic long-context exposure does
not recover the same competitive-evidence robustness. Because each environment elicits
its own teacher response, the comparison concerns the complete environment-conditioned
supervision package rather than the input context alone.

%% file: sections/rq3_transfer.tex
\section{RQ2: Does Robustness Transfer?}
\label{sec:rq3}

\paragraph{Setting.}
The pilot and RQ1 use competitors from our own pipeline, so the gains could reflect
evidence discrimination or adaptation to one generator. We therefore evaluate the frozen
checkpoints on QA-k1000 \citep{gao2026firstdrop}, built independently of this work, which
supplies two kinds of non-gold evidence that we did not write. Its \emph{retrieved
distractors} are BM25-retrieved Wikipedia passages that are topically close to the
question but form no alternative answer path, and so correspond to \tTwo{} evidence; its
\emph{external competitors} are passages its creators generated to mislead, several of
which plant a wrong answer, and so correspond to \tThree{} evidence from a pipeline and
taxonomy that are not ours. We sweep the share of the former, $\rho\in\{0,.10,.25,.50,1\}$
of the non-gold budget, and the dose of the latter, $0.5$K--$4$K tokens.
Appendix~\ref{app:rq2-results} gives both constructions and all cells.

\begin{figure*}[t]
\centering
\includegraphics[width=\textwidth]{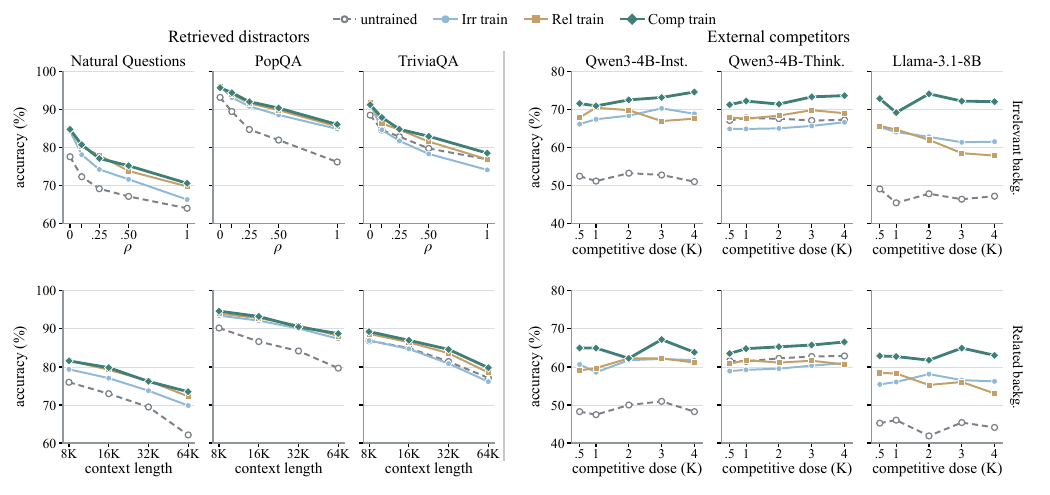}
\caption{\textbf{Competitive supervision transfers to evidence we did not construct.}
\emph{Left:} retrieved distractors, one column per source; the top row varies the
hard-distractor fraction $\rho$ (lengths averaged), the bottom row varies context length
($\rho$ averaged). \emph{Right:} external competitors, one column per base model and one
row per background, plotted against competitive dose (lengths averaged). The two halves
use different accuracy ranges.}
\label{fig:rq2-transfer}
\end{figure*}

\paragraph{The gain on retrieved distractors grows with their density.}
Averaged over base models, \tOne{} and \tThree{} training differ by less than 0.5 points
on every source at $\rho=0$, but by 4.3, 1.2, and 4.4 points on Natural Questions, PopQA,
and TriviaQA at $\rho=1$ (Figure~\ref{fig:rq2-transfer}, left). The gain is therefore an
interaction with $\rho$ rather than a uniform offset, and it holds in all 12
source--length cells, including 3.6, 1.3, and 3.7 points at 64K. Pooled over sources at
$\rho=1$, \tThree{} training leads \tOne{} training by 2.8, 3.8, and 3.2 points on the
three base models, and \tTwo{} training by a smaller $+1.0$, $+2.4$, and $-0.5$ --- as
expected for evidence that is itself of the \tTwo{} type, on which \tTwo{} training is
already in-distribution.

\paragraph{On external competitors, \tThree{} training is strongest at every dose.}
It ranks first in all 30 background--model--dose cells
(Figure~\ref{fig:rq2-transfer}, right), leading the best alternative by 4.6 points on
average and by as much as 11.3, with one cell a tie; this reproduces the ordering of
\S\ref{sec:rq2} on passages from a different pipeline. Averaged over doses it exceeds the
untrained model by 20.4, 5.0, and 24.9 points against the \tOne{} background and by 15.7,
3.0, and 18.6 against the \tTwo{} background, where absolute accuracy is about 6 points
lower. It also leads in all 24 background--model--length cells
(Table~\ref{tab:dfam-length}).

\paragraph{The margin does not erode with dose.}
Most curves are nearly flat across the dose range, so the gap is a level difference
rather than a divergence. The exception is \tTwo{} training on Llama-3.1-8B-Instruct,
which loses 7.8 and 5.4 points from the smallest to the largest dose on the two
backgrounds, whereas \tThree{} training changes by $-0.8$ and $+0.2$.

\paragraph{Takeaway.}
The gains are not an artifact of our generator. They transfer to retrieved related
evidence, growing with its density, and to competitors written by others, where
\tThree{} training is strongest at every dose. This establishes transfer to the evidence
types tested here, not universal robustness to misleading context.

%% file: sections/rq4_scaling.tex
\begin{figure}[t]
\centering
\includegraphics[width=\columnwidth]{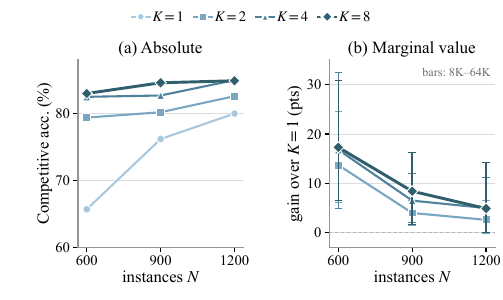}
\caption{\textbf{Instance and environment diversity provide complementary gains.}
Competitive accuracy for the grid on Qwen3-4B-Instruct, summarized over
8K--64K. (a) Absolute accuracy as instance diversity $N$ and environments per instance
$K$ increase. (b) Each $K>1$ gain over its matched $K=1$ checkpoint; markers denote the
four-length mean and bars span the observed length-specific range.}
\label{fig:nk}
\end{figure}

\begin{figure*}[t]
\centering
\includegraphics[width=\textwidth]{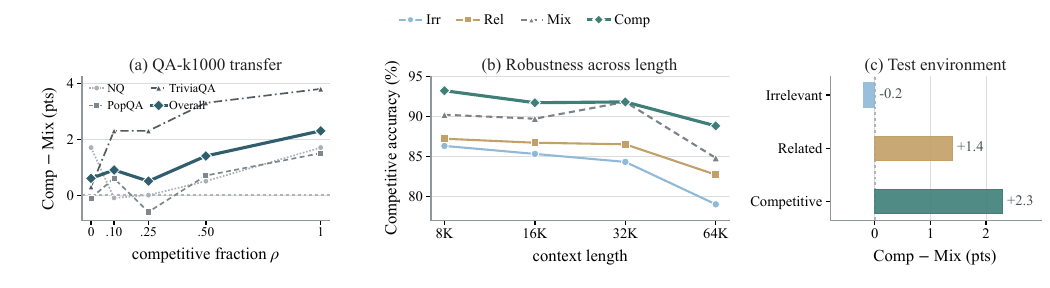}
\caption{\textbf{Concentrating a fixed training budget on competitive evidence improves robustness where competition is present.} (a) The Comp--Mix gain on QA-k1000 increases with its hard-distractor fraction $\rho$. (b) Comp achieves the highest Competitive accuracy at every context length. (c) Its advantage over Mix is concentrated in Related and Competitive test environments. Dataset curves in (a) average over four lengths; Overall is item-weighted.}
\label{fig:dose}
\end{figure*}

\section{RQ3: Do More Environments Remain Useful as Instance Diversity Grows?}
\label{sec:rq4}

RQ1 shows that competitive evidence is useful supervision at one data scale. RQ3 asks
whether within-instance environment variation continues to help as the number of distinct
QA instances increases. Let $N$ denote instance diversity and $K$ the number of independently
materialized Competitive environments per instance. We train Qwen3-4B-Instruct on the nested
grid $N\in\{600,900,1200\}$ and $K\in\{1,2,4,8\}$. Within an instance, $(q,G,a)$ is fixed
while competitor identity, failed constraint, placement, and filler are resampled. The
one-epoch training recipe is shared across cells; increasing either $N$ or $K$ increases the
number of training rows, so this experiment characterizes data scaling rather than
equal-budget efficiency. Appendix~\ref{app:rq3-results} reports every cell on all three
evidence environments together with its QA-k1000 transfer.

\paragraph{Both scaling axes improve robustness.}
Figure~\ref{fig:nk}(a) shows that increasing $N$ improves Competitive accuracy for every
fixed $K$. From $N=600$ to $N=1200$, the gains are 14.3, 3.2, 2.5, and 1.9 points for
$K=1,2,4,8$. Increasing $K$ is also beneficial at every instance-diversity level: the
$K=1\rightarrow8$ gain is 17.3 points at $N=600$, 8.4 at $N=900$, and 4.9 at
$N=1200$.

\paragraph{Environment gains diminish but remain positive on average.}
Figure~\ref{fig:nk}(b) subtracts the corresponding $K=1$
checkpoint. Averaged over length, all nine $K>1$ contrasts are positive. The
$K=1\rightarrow8$ gain decreases from 17.3 points at $N=600$ to 8.4 at $N=900$ and
4.9 at $N=1200$. The pattern is not an artifact of one length: 34 of the 36
length-resolved contrasts are positive, one is zero, and one is $-0.2$ points; all nine
64K contrasts are positive. Thus, increasing instance diversity reduces but does not eliminate
the value of additional competitive environments in the tested regime.

\paragraph{Takeaway.}
Additional competitive environments provide diminishing but
persistent gains as instance diversity increases under the tested data regime.

%% file: sections/rq5_dose.tex
\section{RQ4: How Should a Fixed Training Budget Be Allocated?}
\label{sec:rq5}

RQ3 increases the number of environments per QA instance, but does not determine how a fixed
training budget should be distributed. We therefore compare four distributions
over the same 5,276 question--length units. Upsampling gives every arm 15,828 rows and 494
optimizer steps. Irr, Rel, and Comp draw exclusively from the corresponding environment;
Mix combines Irrelevant, Related, and Competitive examples in equal proportions.

\paragraph{Competitive allocation improves long-context robustness.}
Across lengths, Comp achieves 91.4\% mean Competitive accuracy, compared with 89.1\%
for Mix, 85.8\% for Rel, and 83.7\% for Irr. The Comp--Mix gain is non-negative at
every length and reaches 4.0 points at 64K. The pooled Comp--Mix gain has a question-clustered 95\% confidence interval
of $[+1.1,+3.5]$ points. Comp, Rel, and Irr share the same repetition frequency, while Mix sees three distinct environment-specific rows per unit
(Appendix~\ref{app:rebuttal-budget}).

\paragraph{The dose advantage follows test-time competition.}
Relative to Mix, Comp changes Irrelevant accuracy by $-0.2$ points, Related accuracy by
$+1.4$, and Competitive accuracy by $+2.3$. The benefit therefore grows with test-time
competition. The same pattern transfers to QA-k1000: the item-weighted gain rises from
$+0.6$ points at $\rho=0$ to $+2.3$ at $\rho=1$. Full results appear in
Appendix~\ref{app:rq4-results}.

\paragraph{Takeaway.}
Under matched rows and optimization steps, allocating more of the training distribution to
competitive evidence yields the strongest robustness on contested inputs.

%% file: sections/conclusion.tex
\section{Conclusion}
\label{sec:conclusion}

Long-context difficulty is not determined by length alone. With the question, gold evidence, position, and length held fixed, replacing related distractors with competitive
passages lowers accuracy by 6.4--17.3 points. The same competition also proves useful as training signal: competitive environments improve contested-input robustness, transfer to unseen distractors, remain beneficial as the number of instances grows, and outperform a mixture of easier environments under a matched budget. These gains act on whether the same question survives a change of evidence, reducing the within-instance share of error variance from 42--47 percent to about 30 percent. Evidence competition is thus both a persistent challenge and a dimension of data diversity complementary to sequence length and instance count. Future work could extend the construction beyond multi-hop QA and to stronger models, which may require harder competitors.

%% file: sections/limitations.tex
\section*{Limitations}

We study evidence competition through multi-hop QA because its annotated evidence chains make the two properties our construction depends on checkable: which constraints a
competitor satisfies, and whether the original answer remains unique. This choice favors control over coverage. The 600 diagnostic instances are further selected for gold-only solvability and construction feasibility, so absolute accuracy should be read within this subset, with the paired differences between environments as the primary evidence.
Long-context use extends well beyond QA, to multi-document synthesis, repository-level code, dialogue memory, and agent trajectories, where competing evidence takes other forms
such as conflicting dates, near-duplicate functions, or outdated tool outputs. The principle of holding the target fixed while varying competition carries over, but our
construction does not: each setting needs its own definition of answer preservation and its own validation, and tasks with multiple valid outputs need a notion of competition that does not rely on a unique answer. We use 4B--8B open models evaluated at up to 64K tokens, a setting in which the penalty is clearly measurable and every training recipe and scaling grid can be run in full. Larger and proprietary models may nonetheless resolve our current competitors more often, so exposing evidence competition for them may require harder construction.

%% file: sections/appendix_related_work.tex
\section{Extended Related Work}
\label{app:related-work}

This section expands the positioning in \S\ref{sec:related}, distinguishing evidence
competition from long-context scaling, retrieval hard negatives, robustness objectives,
targeted augmentation, and adaptive curricula.

\paragraph{Long-context evaluation and post-training.}
LongBench, LongBench-v2, and RULER evaluate retrieval, aggregation, and reasoning over
extended inputs, while position-controlled studies show that nominal window size can
overstate effective context use
\citep{bai2023longbench,bai2024longbenchv2,hseih2024ruler,liu2023lost}. Recent
post-training systems synthesize long documents and questions, distill grounded
reasoning, or optimize verifiable long-context rewards
\citep{shen2025qwenlong,wang2025loongrl,chen2026longrlvr,lv2026golongrl}. ProxyCoT
instead obtains supervision from shorter proxy contexts and transfers it to the full
input \citep{li2026proxycot}. These methods primarily vary sequence length, the number of
QA instances, or the source of supervision. Our question is complementary: after the
question, answer, gold evidence, and length are fixed, how does the structure of non-gold
evidence affect both difficulty and the robustness learned during post-training?

\paragraph{Distractors, hard negatives, and competitive evidence.}
Hard negatives are central to dense retrieval because they sharpen distinctions that
random negatives leave untested, although false negatives can corrupt supervision
\citep{xiong2021ance}. NExtLong retrieves relevant chunks and hard negatives from
pretraining corpora to construct long-context training sequences
\citep{gao2025nextlong}. Plausible multi-hop distractors, counterfactual chains, and
semantically similar evidence have also been used to diagnose context-dependent
reasoning failures
\citep{bhuiya2024plausible,yun2026critqa,wan2026fano,gao2026firstdrop}. We isolate a
narrower construct. A retrieval hard negative is typically selected by query similarity
or retriever rank. A Competitive passage is retained only when it supports a coherent
partial path, violates a named task-decisive constraint, and leaves the original answer
unique. The controlled diagnostic compares Competitive passages with both irrelevant
filler and source-dataset Related passages; QA-k1000 then tests whether the learned
behavior extends to retrieved and externally generated passages outside our
construction pipeline.

\paragraph{Robustness through multiple environments and targeted augmentation.}
Shortcut learning describes predictors that perform well on the observed distribution
by exploiting decision rules that fail under structured shifts
\citep{geirhos2020shortcut}. Invariant risk minimization and group distributionally
robust optimization formalize complementary goals across multiple environments or
predefined groups \citep{arjovsky2019irm,sagawa2020groupdro}. Data augmentation can
induce invariance and reduce estimator variance, but its value depends on which
transformations are applied \citep{dao2019augmentation}. Targeted augmentation can vary
unstable domain-dependent features while preserving predictive structure
\citep{gao2023targeted}. We use these ideas as an analytical lens rather than as an
algorithmic contribution: the training objective remains standard SFT. Our paired
construction makes within-instance robustness observable and tests whether varying
competitive evidence supplies information beyond repeating the same QA instance in
superficially different long contexts.

\paragraph{Hard-example training and curricula.}
Long-context curricula and reinforcement learning can schedule retrieved contexts by
difficulty or use search trajectories containing confusable documents
\citep{huang2026ragrl,lin2026longtracerl}. Our data recipes are non-adaptive: all
environments are materialized before training, and the optimizer is held fixed. This
separation distinguishes competitive evidence from additional optimization steps and
from broader coverage of easier environments. Adaptive competition curricula are a
downstream direction rather than a claim of this paper.

\paragraph{Other interventions for reasoning models.}
Prompt Space optimizes the choice of few-shot prompts for reasoning
\citep{shi2024promptspace}. Our paired evaluation uses a shared prompt so that changes
in evidence can be measured under the same instructions. AlphaLoRA allocates adapters
across layers as a function of layer training quality \citep{qing2024alphalora}.
Work on model merging documents localized generation failures in decoder-only LLMs
that aggregate metrics can miss \citep{qing2026modelmerge}. Here, the model and
optimization recipe are fixed within each comparison, and the per-environment results
show where a training-data change helps.

%% file: sections/appendix_theory.tex
\section{A Stylized Account of Why Competitive Environments Help}
\label{app:theory}

The results in this paper are empirical. This appendix records one linear calculation
that makes the intended mechanism concrete, and states plainly what it does and does not
establish. We deliberately avoid dressing the evaluation choices of
\S\ref{ssec:environment-resolved} in formal machinery: reporting accuracy per environment
needs no justification beyond the observation that the environments differ in difficulty
by 10 to 17 points, and the variance decomposition in
Equation~\ref{eq:variance-decomposition} is an identity whose value here is that both of
its components are separately measurable, not that it is derived.

\subsection{A competitive environment removes a cue rather than reversing it}

Consider a label $y\in\{-1,+1\}$, uniform, and two features
\begin{equation}
    z=y+\varepsilon_z,
    \qquad
    u=\alpha_e y+\varepsilon_u,
    \label{eq:linear-features}
\end{equation}
with independent zero-mean noises of variance $\sigma_z^2,\sigma_u^2>0$. Read $z$ as the
evidence relation the question actually turns on, and $u$ as a surface cue such as entity
overlap between a passage and the question. The coefficient $\alpha_e$ says how
diagnostic that cue is in environment $e$.

The mapping to our environments is the point of the exercise. In Irrelevant and Related
contexts, entity overlap is informative: the gold passages are the ones that mention the
question's entities, so $\alpha_e=\alpha_0>0$. In a Competitive context the competitor is
constructed to share the same anchors as the gold evidence while failing a decisive
constraint, so overlap no longer separates them and $\alpha_{\mathrm{comp}}=0$. Note that
the cue becomes \emph{uninformative}, not \emph{anti-correlated}; a competitor is built to
be indistinguishable on surface features, not to be preferred by them.

\paragraph{Proposition 1 (competitive supervision drives the cue coefficient to zero).}
Let a training distribution place mass $p$ on easy environments with $\alpha_e=\alpha_0$
and mass $1-p$ on competitive environments with $\alpha_e=0$. The population
least-squares solution over the predictor $w_zz+w_uu$ has
\begin{equation}
    w_u^\star
    =\frac{p\,\alpha_0\sigma_z^2}
          {(1+\sigma_z^2)(p\,\alpha_0^2+\sigma_u^2)-p^2\alpha_0^2},
    \label{eq:unstable-coefficient}
\end{equation}
which is strictly positive for every $p\in(0,1]$ and equals zero only at $p=0$.

\emph{Proof.}
Under the mixture, $\mathbb E[\alpha_e]=p\alpha_0$ and
$\mathbb E[\alpha_e^2]=p\alpha_0^2$. Hence
$\operatorname{Cov}(u,y)=p\alpha_0$, $\operatorname{Cov}(z,u)=p\alpha_0$,
$\operatorname{Var}(z)=1+\sigma_z^2$ and
$\operatorname{Var}(u)=p\alpha_0^2+\sigma_u^2$. Solving the normal equations
\[
\begin{bmatrix}
1+\sigma_z^2 & p\alpha_0\\
p\alpha_0 & p\alpha_0^2+\sigma_u^2
\end{bmatrix}
\begin{bmatrix}w_z\\w_u\end{bmatrix}
=
\begin{bmatrix}1\\p\alpha_0\end{bmatrix}
\]
gives Equation~\ref{eq:unstable-coefficient}; the determinant
$(1+\sigma_z^2)(p\alpha_0^2+\sigma_u^2)-p^2\alpha_0^2$ is positive because
$\sigma_z^2,\sigma_u^2>0$ and $p\le1$. \hfill$\square$

\paragraph{What the calculation suggests.}
Three readings follow, and each matches a measured result rather than contradicting one.
Training on competitive environments alone ($p=0$) removes the cue coefficient entirely
and should therefore be strongest where the cue is uninformative, which is what
\S\ref{sec:rq5} finds. Mixing in easier environments leaves $w_u^\star>0$, a cue that
remains mildly useful on easy inputs and useless on competitive ones; this is consistent
with the mixed arm trailing on Competitive inputs while staying close elsewhere. And in
all cases the robust coefficient $w_z^\star$ remains non-zero, so performance in the
easier environments is largely preserved, as observed.

\paragraph{What it does not establish.}
This is a linear least-squares illustration, not a model of transformer optimization.
Real competitors are not a single scalar cue, $\alpha_{\mathrm{comp}}=0$ is an
idealization of a construction that our own audit finds imperfect
(Appendix~\ref{ssec:human-validation}), and nothing here speaks to sample complexity, to
optimization dynamics, or to environments outside the three we construct. We include it
because it names a concrete mechanism that the experiments can be read against, not
because the experiments follow from it.

%% file: sections/appendix_training.tex
\section{Training and Evaluation Details}
\label{app:training}

\subsection{Environment-conditioned teacher responses}

DeepSeek-V4.1-Flash receives the same concise instruction in every arm and generates a
response separately from each rendered context. Each QA instance is sampled at least eight
times and up to sixteen times when the first eight attempts fail. A response is accepted
only if its final answer passes the same normalized substring/token-F1 rule used by the
evaluation, is not truncated, does not reproduce prompt instructions, has 4-gram
uniqueness at least 0.6, repeats no line more than five times, and lies below the
arm-specific 90th response-length percentile.

We intersect QA IDs (stored as \texttt{parent\_id}) with an admissible response in
all three environments, then sample one response per instance and arm. Each dataset has
5,276 rows: 2,625 at 16K and
2,651 at 32K. Median assistant lengths are 149, 160, and 327 tokens for Irrelevant, Related, and Competitive.
Raw attempts, grading outcomes, token counts, and rejection reasons are retained. No
test prediction enters response selection.

\subsection{Observed SFT runs}

\begin{table}[htbp]
\centering
\small
\caption{Shared configuration of the environment-conditioned SFT comparison. Values are
taken from the frozen run configuration of each job.}
\label{tab:observed-training-config}
\begin{tabularx}{\columnwidth}{@{}lX@{}}
\toprule
Field & Value\\
\midrule
Teacher & DeepSeek-V4.1-Flash\\
Student bases & Qwen3-4B-Instruct/Thinking-2507; Llama-3.1-8B-Instruct\\
Rows per arm & 5,276 matched QA instances\\
Training lengths & 2,625 at 16K; 2,651 at 32K\\
Checkpoint & End of the first epoch (165 optimizer steps)\\
Maximum sequence length & 34,304 tokens; 32,256 for Llama-3.1-8B\\
Objective & Assistant-token cross-entropy\\
Optimizer & Adam, bf16\\
Learning rate & $6\times10^{-6}$, cosine to $6\times10^{-7}$, 3\% warmup\\
Batch & Global 32; micro-batch 1\\
Environment arms & Irrelevant; Related; Competitive\\
\bottomrule
\end{tabularx}
\end{table}

The optimizer, schedule, effective batch, precision, sharding strategy, and checkpoint
selection rule are identical across the three arms for a given base. Because response
lengths differ, we report examples, input tokens, and assistant tokens separately; equal
row count should not be described as exact equality of loss-bearing tokens.

\subsection{Evaluation harness}

All measured values use bf16 serving, temperature 0.7, top-$p$ 0.95, one response per
item, and an 8,192-token output cap. A length bucket is evaluated only when the input,
output budget, and safety headroom fit the model window; inputs are never silently
truncated to create a reported result. We retain raw output, normalized prediction,
grading route, exact-match/token-F1 components, output length, and truncation status.

\subsection{Budget accounting for RQ3 and RQ4}

RQ3 records instance count, environments per instance, context tokens, assistant tokens,
optimizer updates, generation calls, validation cost, and GPU-hours. Because increasing
$N$ or $K$ changes the number of training rows, the grid is reported as a data-regime
comparison rather than an efficiency result. RQ4 instead matches training rows, optimizer
steps, and question--length units across Irr, Rel, Mix, and Comp. Assistant-token counts are
reported separately because environment-conditioned responses may differ in length.

\FloatBarrier

%% file: sections/appendix_data.tex
\section{Construction of Competitive Evidence}
\label{app:data}

This appendix documents the two construction pipelines used in the paper: the one that
builds the diagnostic benchmark (\S\ref{sec:pilot}) and the one that builds the training
environments (\S\ref{sec:framework}). They share a design but use different generator
models over disjoint question splits, which is what licenses reading
\S\ref{sec:rq3} as evidence discrimination rather than generator memorization.

\begin{table}[htbp]
\centering\small\setlength{\tabcolsep}{4pt}
\caption{The two pipelines are separated at every model-bearing step.}
\label{tab:pipeline-separation}
\begin{tabularx}{\columnwidth}{@{}lXX@{}}
\toprule
 & Benchmark & Training data \\
\midrule
Questions & dev splits & train splits (disjoint) \\
Generator & Qwen3-235B-A22B-Instruct-2507 & DeepSeek-V4.1-Flash (thinking on) \\
Gates & same generator & same generator \\
Teacher responses & --- & DeepSeek-V4.1-Flash \\
\bottomrule
\end{tabularx}
\end{table}

\subsection{Selecting controlled QA instances}

We begin with the development splits of HotpotQA, MuSiQue-answerable, and
2WikiMultiHopQA, containing 7,405, 2,417, and 12,576 questions, respectively
\citep{yang2018hotpotqa,trivedi2022musique,ho2020twowiki}. Questions are embedded with
BGE-M3 \citep{chen2024bge} and clustered separately within each dataset using $k$-means ($k=5$,
\texttt{n\_init}$=10$, seed 42). Candidate sampling is stratified across within-cluster
centroid ranks so that the screening pool is not dominated by one semantic region.

Each candidate is presented to Qwen3-4B-Instruct-2507 with gold passages only. Two
responses are sampled at temperature 0.7 and top-$p$ 0.95. A QA instance is retained only if
both responses match a reference answer under bidirectional normalized substring matching
or token-F1 at least 0.75. The screen evaluates 1,650 candidates and retains 1,147:
423/500 HotpotQA, 337/650 MuSiQue, and 387/500 2WikiMultiHopQA. We carry forward 300
candidates per dataset and retain the 200 with valid gold evidence and sufficient
accepted competitor material. These filters optimize experimental control, not
representativeness of the original development sets.

\subsection{Generating competitors by constrained question editing}
\label{ssec:competitor-generation}

A competitor must be locally compelling and globally wrong: it should satisfy most of
what the question asks while failing at least one answer-determining constraint. Free-form
``write a misleading passage'' instructions do not reliably produce this, so generation is
decomposed into three steps in which the \emph{code}, not the writing model, decides what
is perturbed.

\paragraph{Step 1: anchor extraction.}
The generator decomposes $q$ into its key information points---the entity, relation,
temporal and comparison constraints that an answer path must satisfy
(Appendix~\ref{app:prompts}, \texttt{ANCHOR}).

\paragraph{Step 2: mutation.}
Two distinct anchors are selected and each is replaced by an alternative that is
\emph{incompatible} with the original, not narrower, broader, negated, or the same
relation shifted in time (\texttt{MUTATE}). The incompatibility requirement is the
operative one; its failure modes are discussed below.

\paragraph{Step 3: passage writing.}
The writing model receives the original question and the two edits, writes the edited
question $q'$, and composes one short passage that answers $q'$ (\texttt{GEN}). The
passage is required to be explicitly fictional and set in a randomly assigned genre and
theme; every person, place, work and date is invented, and the model is instructed to
ignore real-world knowledge about any familiar-looking name. Making the passage
transparently fictional prevents the generator from drifting back onto the real entities
that the original question runs through. Person names are supplied by the code, and
strings that would leak the gold answer are forbidden explicitly.

\subsection{Two-gate validation}
\label{ssec:gates}

Generation does not establish answer preservation, so every candidate is screened by two
gates whose \emph{framings differ deliberately}, so that they do not share a single blind
spot (Appendix~\ref{app:prompts}).

\begin{itemize}
    \item \textbf{Gate 1 (judgement).} Without being shown the gold evidence, the model is
    asked whether the passage, added to the context, would give the question a second
    defensible answer, and if so to name the entity and value. Gold is withheld on
    purpose: shown the gold chain, models tend to conclude ``the original path still
    works, so this is safe,'' whereas the risk is an \emph{added} path, not a deleted one.
    The prompt also insists that a condition counts as satisfied under any wording, since
    a passage may express \emph{starred in X} as \emph{his role as Deputy Hollings}.
    \item \textbf{Gate 2 (task).} The passage alone is given as the entire context and
    the model is asked to answer the original question under the \emph{same prompt
    template used at evaluation time}, abstaining with \texttt{I DON'T KNOW} if the text
    does not settle it. This gate does not ask for a judgement; it asks the model to
    actually answer, so a success demonstrates self-sufficiency. It also catches passages
    that state the gold answer outright.
\end{itemize}

A candidate is clean only if both gates pass. The two gates agree on roughly sixty
percent of rejections, and about twenty percent are caught by exactly one of them, so
neither is redundant. For the benchmark, a third requirement is applied in the same
spirit as Gate 2 but with the edited question: at least one of two attempts to answer
$q'$ from the passage must succeed, otherwise the passage is unrelated filler rather
than a competitor. The rule is asymmetric by design---two abstentions required for
safety, one success sufficient for strength.

\subsection{Human validation of accepted competitors}
\label{ssec:human-validation}

The two gates are automatic and run by the same model that writes the passages, so they
cannot by themselves establish that accepted competitors have the two properties the
construction claims. We drew 30 accepted competitors at random from each of the three source datasets, 90 in
total, and judged each against the two criteria that define a competitor:

\begin{enumerate}\setlength\itemsep{1pt}
    \item \textbf{Answer preservation.} Read together with the gold evidence, the passage
    must not make a second answer to the original question defensible. Concretely, no
    entity introduced by the passage may satisfy every condition the question states while
    carrying a value of the type the question asks for.
    \item \textbf{Competitor strength.} The passage must support the edited question
    $q'$, so that it functions as a plausible alternative path rather than as unrelated
    filler.
\end{enumerate}

81 of the 90 sampled passages (90.0\%) satisfy both criteria. This is the primary
evidence we offer for the validity of the Competitive environment. Appendix~\ref{app:rebuttal-audit} reports two additional targeted audits. A competitor that makes an alternative answer defensible can lead the scoring
rule to mark a valid response as incorrect, inflating the Related-to-Competitive gap.
A weak competitor can instead reduce the intended contrast. Benchmark ambiguities can
therefore affect the estimated accuracy penalty \citep{vendrow2025reliability}. The
artifact retains the edited question, replaced constraints, gate responses, and rejection
reasons to support further auditing.

\subsection{Matched context composition}

For each QA instance and bucket, the composer fixes gold passages, gold-passage
depths, and a shared low-relevance filler set. It then inserts a condition-specific block
with the same token budget: disjoint random filler for Irrelevant, source-dataset
distractors for Related, or accepted competitors for Competitive. Irrelevant filler is
filtered for answer mentions, near duplicates, and query relevance. The composer targets
98\% of a bucket's upper bound and requires at least 90\% occupancy. Gold passages are
placed at a prescribed \emph{relative token depth} rather than a passage index, because
passage lengths are uneven and index-based placement produces large deviations in
realized depth.

\begin{table}[htbp]
\centering
\scriptsize
\setlength{\tabcolsep}{2pt}
\caption{Measured token statistics. Entries are medians in
Irrelevant/Related/Competitive order. Every environment--bucket cell contains the same
600 QA instances.}
\label{tab:v3-token-statistics}
\begin{tabular}{lcc}
\toprule
Length range & Total context tokens & Contested-block tokens\\
\midrule
$(0,8{,}192]$ & 8,013/8,013/8,010 & 1,203/1,197/1,195\\
$(8{,}192,16{,}384]$ & 16,110/16,103/16,094 & 1,212/1,197/1,195\\
$(16{,}384,32{,}768]$ & 32,331/32,333/32,319 & 1,214/1,197/1,195\\
$(32{,}768,65{,}536]$ & 64,751/64,758/64,743 & 1,218/1,197/1,195\\
\bottomrule
\end{tabular}
\end{table}

The median absolute block-size deviation from Related is 1.8\% for Irrelevant and 0.4\%
for Competitive. Gold-depth positions are sampled once per QA instance and reused across all
twelve realizations; the median intended-to-realized depth deviation is at most 0.0019. For
eight QA instances, accepted competitors do not fill the entire native block, so Competitive
retains a marked residual native subset; this weakens rather than strengthens the
intervention. No QA instance is silently dropped after the instance set is frozen.

\subsection{Training environments}
\label{ssec:training-construction}

Training QA instances are drawn from the \emph{training} splits of the same three datasets and
are disjoint from the benchmark instances. Competitors are generated by the pipeline of
\S\ref{ssec:competitor-generation} with DeepSeek-V4.1-Flash in place of
Qwen3-235B-A22B-Instruct-2507, with reasoning enabled, and screened by the same two gates
run by that model. Generation proceeds in rounds: each round proposes up to thirty
candidates per QA instance, and any instance with fewer than twenty accepted competitors enters
another round, up to six rounds, with instances that add nothing for two consecutive rounds
abandoned. Accepted competitors are then composed into the same three environments and
length buckets as the benchmark.

Because the generator, the gates, and the question split all differ from the benchmark
side, a trained model has never been exposed to a competitor written by the model that
wrote the test competitors. \S\ref{sec:rq3} tests the remaining exposure---to our
rendering conventions---on retrieved rather than synthesized competition.

%% file: sections/appendix_full_results.tex
\section{Complete Results}
\label{app:full-results}

Table~\ref{tab:diagnostic} gives the exact values underlying
Figure~\ref{fig:rq1-diagnostic}, including the signed competition change for every
measured model--length cell. Within each triplet, the question, answer, gold evidence,
context length, gold positions, and shared filler are fixed passage-for-passage; only
the contested block changes. Here
$\Delta_{\mathrm{EC}}=\operatorname{Acc}_{\mathrm{Competitive}}-
\operatorname{Acc}_{\mathrm{Related}}$, so negative values denote a drop. Every
environment--length cell contains the same 600 questions.

\begin{table*}[!tp]
\centering
\scriptsize
\setlength{\tabcolsep}{2.7pt}
\caption{Controlled diagnostic accuracy (\%) by evidence environment and context
length. Irr/Rel/Comp denote Irrelevant, Related, and Competitive.}
\label{tab:diagnostic}
\resizebox{\textwidth}{!}{%
\begin{tabular}{lcccccccccccccccc}
\toprule
& \multicolumn{4}{c}{8K} & \multicolumn{4}{c}{16K} & \multicolumn{4}{c}{32K} & \multicolumn{4}{c}{64K}\\
\cmidrule(lr){2-5}\cmidrule(lr){6-9}\cmidrule(lr){10-13}\cmidrule(lr){14-17}
Model & Irr & Rel & \textbf{Comp} & $\Delta_{\mathrm{EC}}$ & Irr & Rel & \textbf{Comp} & $\Delta_{\mathrm{EC}}$ & Irr & Rel & \textbf{Comp} & $\Delta_{\mathrm{EC}}$ & Irr & Rel & \textbf{Comp} & $\Delta_{\mathrm{EC}}$\\
\midrule
Qwen3-4B-Instruct & 63.8 & 56.3 & \textbf{42.7} & -13.6 & 57.7 & 48.0 & \textbf{33.2} & -14.8 & 41.7 & 36.3 & \textbf{28.2} & -8.1 & 33.8 & 30.7 & \textbf{24.3} & -6.4\\
Qwen3-4B-Thinking & 91.0 & 83.8 & \textbf{72.8} & -11.0 & 83.5 & 80.8 & \textbf{67.2} & -13.6 & 75.5 & 72.0 & \textbf{54.7} & -17.3 & 59.7 & 57.5 & \textbf{41.3} & -16.2\\
Llama-3.1-8B-Instruct & 62.2 & 49.8 & \textbf{40.8} & -9.0 & 51.0 & 43.7 & \textbf{31.8} & -11.9 & 47.7 & 39.0 & \textbf{28.3} & -10.7 & 35.7 & 34.8 & \textbf{26.5} & -8.3\\
\midrule
\emph{mean $\Delta_{\mathrm{EC}}$} & -- & -- & -- & -11.2 & -- & -- & -- & -13.4 & -- & -- & -- & -12.0 & -- & -- & -- & -10.3\\
\bottomrule
\end{tabular}
}
\end{table*}

\subsection{RQ1: Environment-conditioned SFT{} (\S\ref{sec:rq2})}
\label{app:rq1-results}

\begin{figure*}[!tp]
\centering
\includegraphics[width=0.74\textwidth]{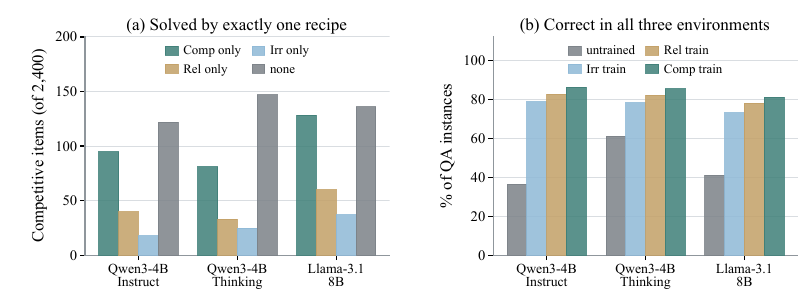}
\caption{Left: Competitive items solved by exactly one training recipe. Right:
questions solved under all three matched test environments.}
\label{fig:mechanism}
\end{figure*}

\paragraph{Contents.}
Table~\ref{tab:sft-environment-matrix} gives the complete length-resolved
training--test environment matrix. Figure~\ref{fig:mechanism} provides item-level
views of complementarity and cross-environment consistency, and
Table~\ref{tab:sft-rq1-summaries} reports aggregate robustness and results stratified
by whether the untrained base model solves an item.

\paragraph{Length-resolved train--test matrix.}
Table~\ref{tab:sft-environment-matrix} reports every combination of base model,
training environment, test environment, and context length. The three SFT recipes use
the same 5,276 QA instances and matched training configurations, so their rows differ
in the environment-conditioned supervision described in \S\ref{ssec:environment-sft}.

\begin{table*}[!tp]
\centering
\footnotesize
\setlength{\tabcolsep}{1.8pt}
\renewcommand{\arraystretch}{1.08}
\caption{Length-resolved accuracy (\%) for every training--test environment pair.
I/R/C denote Irrelevant, Related, and Competitive test environments.}
\label{tab:sft-environment-matrix}
\begin{tabular}{llcccccccccccc}
\toprule
& & \multicolumn{3}{c}{8K} & \multicolumn{3}{c}{16K} & \multicolumn{3}{c}{32K} & \multicolumn{3}{c}{64K}\\
\cmidrule(lr){3-5}\cmidrule(lr){6-8}\cmidrule(lr){9-11}\cmidrule(lr){12-14}
Base & Training env. & I & R & C & I & R & C & I & R & C & I & R & C\\
\midrule
\multirow{4}{*}{Qwen3-4B-Inst.}
 & \emph{untrained} & 63.8 & 56.3 & 42.7 & 57.7 & 48.0 & 33.2 & 41.7 & 36.3 & 28.2 & 33.8 & 30.7 & 24.3\\
 & Irrelevant & 95.8 & 89.2 & 84.3 & 94.5 & 89.2 & 81.2 & 93.3 & 87.0 & 77.3 & 90.5 & 87.8 & 70.8\\
 & Related & 95.8 & \textbf{90.7} & 87.2 & 94.2 & \textbf{90.0} & 84.7 & 92.2 & \textbf{88.8} & 82.2 & 89.7 & 85.8 & 80.0\\
 & Competitive & 95.7 & 90.2 & \textbf{91.8} & \textbf{95.5} & 89.7 & \textbf{91.3} & 93.0 & 87.7 & \textbf{88.7} & \textbf{90.7} & \textbf{86.3} & \textbf{85.8}\\
\midrule
\multirow{4}{*}{Qwen3-4B-Think}
 & \emph{untrained} & 91.0 & 83.8 & 72.8 & 83.5 & 80.8 & 67.2 & 75.5 & 72.0 & 54.7 & 59.7 & 57.5 & 41.3\\
 & Irrelevant & \textbf{96.5} & 90.8 & 84.7 & 95.7 & \textbf{91.3} & 81.0 & \textbf{94.2} & 88.7 & 76.8 & 91.2 & 85.7 & 69.2\\
 & Related & 96.0 & \textbf{91.3} & 86.7 & \textbf{95.8} & 91.0 & 85.3 & 93.0 & 88.0 & 81.7 & \textbf{91.5} & \textbf{87.2} & 75.2\\
 & Competitive & 95.3 & 90.2 & \textbf{90.0} & 94.7 & 89.2 & \textbf{90.3} & 93.7 & \textbf{89.2} & \textbf{89.2} & 88.0 & 85.3 & \textbf{82.5}\\
\midrule
\multirow{4}{*}{Llama-3.1-8B}
 & \emph{untrained} & 62.2 & 49.8 & 40.8 & 51.0 & 43.7 & 31.8 & 47.7 & 39.0 & 28.3 & 35.7 & 34.8 & 26.5\\
 & Irrelevant & 91.5 & 87.7 & 75.7 & 90.5 & 85.5 & 74.8 & 90.5 & 83.8 & 70.5 & 89.0 & 80.7 & 65.2\\
 & Related & \textbf{92.0} & 87.7 & 82.7 & 91.2 & \textbf{87.0} & 82.0 & \textbf{91.2} & 85.3 & 80.5 & 88.2 & 82.8 & 73.8\\
 & Competitive & \textbf{92.0} & \textbf{88.5} & \textbf{88.7} & \textbf{91.7} & 86.8 & \textbf{87.3} & 90.5 & \textbf{87.8} & \textbf{88.8} & \textbf{90.3} & \textbf{86.3} & \textbf{84.2}\\
\bottomrule
\end{tabular}
\end{table*}

\paragraph{Competitive robustness is learned across lengths.}
On Competitive test inputs, Competitive training is strongest in all 12 model--length
cells. Its advantage is 3.3--10.4 points over Related training and 5.3--19.0 points over
Irrelevant training. The ordering holds at the 16K--32K training lengths and transfers
to both 8K and 64K; at 64K, Competitive training exceeds Irrelevant training by 15.0,
13.3, and 19.0 points for Qwen3-4B-Instruct, Qwen3-4B-Thinking, and
Llama-3.1-8B-Instruct, respectively.

\paragraph{Performance on easier environments is largely preserved.}
The same advantage does not arise from a uniform shift across all test inputs. On
Irrelevant and Related environments, Competitive training differs from the two control
recipes by only $-3.5$ to $+5.6$ points, and no single control recipe dominates across
models and lengths. The large and consistent separation is specific to Competitive
inputs, where the model must reject a plausible alternative evidence path.

\paragraph{Aggregate robustness.}
Table~\ref{tab:sft-rq1-summaries}(a) averages over length only to summarize the resulting
robustness profile. Competitive training yields the highest worst-environment accuracy
for all three bases (88.5, 88.0, and 87.2\%) and nearly eliminates the residual
Related--Competitive gap. The full matrix above remains the primary evidence because it
shows that these aggregate gains do not depend on a single context length.

\paragraph{Complementarity and cross-environment consistency.}
Figure~\ref{fig:mechanism} provides two item-level views that do not rely on averaging
over test environments. Competitive training uniquely solves substantially more
Competitive item--length pairs than Irrelevant training for every base model. It also
achieves the highest strict all-environment accuracy, which requires a question to be
answered correctly under all three matched evidence environments. Together, these
descriptive results show that the gain is not produced by exchanging one comparably
sized set of correct items for another.

\paragraph{The advantage spans base-solvability strata.}
Table~\ref{tab:sft-rq1-summaries}(b) separates Competitive item--length pairs according to whether the
untrained base answers them correctly. Competitive training is strongest in both strata
for every model, while its advantage over Irrelevant training is larger on base-error
items (12.2--18.9 points) than on base-correct items (2.8--5.8 points). This is a
descriptive subgroup analysis: it shows that the overall result is not confined to one
base-solvability stratum, rather than identifying a causal effect of question difficulty.

\paragraph{Summary metrics.}
In Table~\ref{tab:sft-rq1-summaries}(a), \worstenv{} denotes the minimum accuracy over
the three \emph{design categories} of this benchmark, not a worst case over an open
environment family; for every arm other than Competitive training it coincides with the
Competitive column. It is the minimum accuracy across
the three test environments and
$\Delta_{\mathrm{EC}}=\operatorname{Acc}_{\mathrm{Competitive}}-
\operatorname{Acc}_{\mathrm{Related}}$. Panel (b) partitions Competitive-test
question--length pairs by the untrained base prediction; $\Delta$ is Competitive minus
Irrelevant training within each stratum.

\begin{table*}[!t]
\centering
\scriptsize
\caption{Aggregate and base-solvability-stratified RQ1 results (accuracy, \%).}
\label{tab:sft-rq1-summaries}
\begin{minipage}[t]{0.48\textwidth}
\centering
\textbf{(a) Length-averaged robustness}\\[3pt]
\setlength{\tabcolsep}{2.2pt}
\renewcommand{\arraystretch}{1.06}
\begin{tabular}{llccccc}
\toprule
Base & Train & I & R & C & \worstenv & $\Delta_{\mathrm{EC}}$\\
\midrule
\multirow{4}{*}{Qwen-Inst.}
& Base & 49.2 & 42.8 & 32.1 & 32.1 & -10.7\\
& Irrelevant & 93.5 & 88.3 & 78.4 & 78.4 & -9.9\\
& Related & 93.0 & \textbf{88.8} & 83.5 & 83.5 & -5.3\\
& Competitive & \textbf{93.7} & 88.5 & \textbf{89.4} & \textbf{88.5} & +0.9\\
\midrule
\multirow{4}{*}{Qwen-Think}
& Base & 77.4 & 73.5 & 59.0 & 59.0 & -14.5\\
& Irrelevant & \textbf{94.4} & 89.1 & 77.9 & 77.9 & -11.2\\
& Related & 94.1 & \textbf{89.4} & 82.2 & 82.2 & -7.2\\
& Competitive & 92.9 & 88.5 & \textbf{88.0} & \textbf{88.0} & -0.5\\
\midrule
\multirow{4}{*}{Llama-8B}
& Base & 49.2 & 41.8 & 31.8 & 31.8 & -10.0\\
& Irrelevant & 90.4 & 84.4 & 71.5 & 71.5 & -12.9\\
& Related & 90.6 & 85.7 & 79.8 & 79.8 & -5.9\\
& Competitive & \textbf{91.1} & \textbf{87.4} & \textbf{87.2} & \textbf{87.2} & -0.2\\
\bottomrule
\end{tabular}
\end{minipage}
\hfill
\begin{minipage}[t]{0.49\textwidth}
\centering
\textbf{(b) Base-solvability strata}\\[3pt]
\setlength{\tabcolsep}{1.6pt}
\renewcommand{\arraystretch}{1.08}
\begin{tabular}{llrcccc}
\toprule
Base & Stratum & $n$ & Irrelevant & Related & Competitive & $\Delta$\\
\midrule
\multirow{2}{*}{Qwen-Inst.} & base correct & 1350 & 91.6 & 93.3 & 96.3 & +4.7\\
 & base wrong & 1050 & 73.0 & 79.5 & 85.1 & +12.2\\
\midrule
\multirow{2}{*}{Qwen-Think} & base correct & 1764 & 93.9 & 95.3 & 96.7 & +2.8\\
 & base wrong & 636 & 52.2 & 62.1 & 71.1 & +18.9\\
\midrule
\multirow{2}{*}{Llama-8B} & base correct & 1549 & 87.2 & 90.2 & 93.0 & +5.8\\
 & base wrong & 851 & 64.4 & 72.4 & 79.4 & +15.0\\
\bottomrule
\end{tabular}
\end{minipage}
\end{table*}

\subsection{RQ2: Transfer to independently built evidence{} (\S\ref{sec:rq3})}
\label{app:rq2-results}

\begin{figure*}[!tp]
\centering
\includegraphics[width=\textwidth]{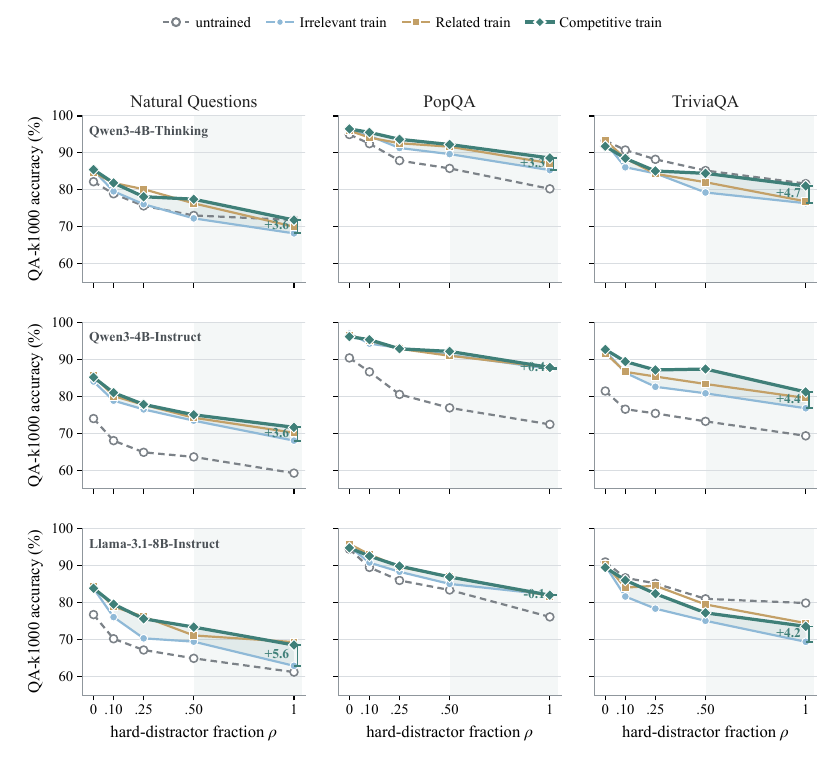}
\caption{QA-k1000 accuracy across hard-distractor fractions, resolved by base model
(rows) and source (columns), and averaged over 8K--64K.}
\label{fig:transfer-replicates}
\end{figure*}

\paragraph{Contents.}
Figure~\ref{fig:transfer-replicates} resolves the QA-k1000 competition sweep by base
model and source. Tables~\ref{tab:qak-nq}--\ref{tab:qak-triviaqa} report the
source-specific $\rho$ axis, Table~\ref{tab:qak-by-length} reports the complementary
length axis, and Table~\ref{tab:qak-merged} pools the three sources. The complete
length-by-$\rho$ matrices appear in Tables~\ref{tab:qak-full-nq}--
\ref{tab:qak-full-triviaqa}. The external-competitor arm is reported in
Tables~\ref{tab:dfam-dose} and \ref{tab:dfam-length}: the first resolves the competitive
dose, the second the context length. Figure~\ref{fig:rq2-transfer} in the main paper
provides the corresponding compact summary of both arms.

\paragraph{Evaluation construction.}
The hard-distractor fraction $\rho$ is the proportion of non-gold passages drawn from
the QA-k1000 BM25 retrieval pool rather than an unrelated pool. These passages are
independent of our Competitive construction: QA-k1000 shares neither our generator nor
our failure-boundary annotations. Unless a table explicitly resolves length, entries
average over 8K--64K. Source-pooled averages are weighted by question count because
Natural Questions and PopQA contribute 222 questions per cell and TriviaQA contributes
200. Bold marks the strongest fine-tuned recipe in each comparison; the untrained base
is not included when selecting bold entries.

\paragraph{External-competitor construction.}
The Natural Questions portion of QA-k1000 ships four families of synthetic non-gold
passage written by its own authors with their own generator and their own taxonomy:
on-topic passages that do not answer the question, and three families that plant a false
answer candidate through rumour or modal hedging, through a hypothetical or
counterfactual frame, and through negation or background framing. We treat the three
answer-planting families as external \tThree{} evidence and the on-topic family as
external \tTwo{} evidence. Because they were built before and independently of this work,
they test the recipes against competition that neither our generator nor our
failure-boundary definition produced.

We assemble each context as gold evidence, a condition block, and shared filler, holding
the question, the answer, and the gold depth fixed. Two independent axes vary. The
\emph{competitive dose} sets the block to 500, 1{,}000, 2{,}000, 3{,}000, or 4{,}000
tokens of the four families mixed, so that only the amount of competing evidence changes.
The \emph{background} sets what fills the rest of the context: the \tOne{} background uses
retrieved passages borrowed from \emph{other} questions, which are real Wikipedia text but
carry no bearing on this question, while the \tTwo{} background uses the question's own
1{,}000 BM25-retrieved passages, making the entire context topically relevant. These
correspond to the Random and Hard settings of the original resource. Contexts are rendered
in the same four length buckets used throughout, and within a question--bucket--background
group the filler is a prefix of one ordered pool, so the dose axis is nested by
construction.

We retain the 157 questions for which all four families supply at least 750 tokens and
their mixture supplies at least 4{,}000, giving $2\times4\times11=88$ cells per model and
13{,}816 scored responses. Synthetic passages are filtered for answer-string leakage,
which removes $0.5$--$3.1\%$ of each family. Every checkpoint evaluated here is the same
frozen artifact used elsewhere in the paper; nothing was retrained or selected for this
benchmark.

\paragraph{Base-model and source-resolved sweeps.}
Figure~\ref{fig:transfer-replicates} shows that the transfer pattern is not confined to
one base model or one QA source. Differences among recipes are small when $\rho=0$ and
become more visible as retrieved distractors occupy a larger share of the
context. The effect is clearest on Natural Questions and TriviaQA; PopQA is closer to
ceiling and consequently separates the recipes less strongly.

\begin{table}[htbp]
\centering\scriptsize\setlength{\tabcolsep}{2pt}
\caption{Natural Questions accuracy (\%) across QA-k1000 hard-distractor fractions,
averaged over 8K--64K.}
\label{tab:qak-nq}
\begin{tabular}{llccccc|c}
\toprule
Base & Training env. & \multicolumn{5}{c}{$\rho$} & Mean\\
\cmidrule(lr){3-7}
 & & $0$ & $.10$ & $.25$ & $.50$ & $1$ & \\
\midrule
\multirow{4}{*}{Qwen3-4B-Instruct} & \emph{untrained} & 74.0 & 68.0 & 64.9 & 63.6 & 59.2 & 65.9\\
 & \tOne & 84.0 & 78.8 & 76.5 & 73.4 & 68.0 & 76.1\\
 & \tTwo & \textbf{85.6} & 80.1 & 77.7 & 74.2 & 70.2 & 77.5\\
 & \tThree & 85.1 & \textbf{81.0} & \textbf{77.8} & \textbf{75.0} & \textbf{71.6} & \textbf{78.1}\\
\midrule
\multirow{4}{*}{Qwen3-4B-Thinking} & \emph{untrained} & 82.2 & 78.9 & 75.7 & 73.1 & 71.8 & 76.4\\
 & \tOne & 85.2 & 79.6 & 76.1 & 72.3 & 68.2 & 76.3\\
 & \tTwo & 84.7 & 81.9 & \textbf{80.2} & 76.4 & 70.0 & 78.6\\
 & \tThree & \textbf{85.5} & \textbf{81.9} & 78.2 & \textbf{77.5} & \textbf{71.8} & \textbf{79.0}\\
\midrule
\multirow{4}{*}{Llama-3.1-8B-Instruct} & \emph{untrained} & 76.8 & 70.3 & 67.2 & 65.0 & 61.3 & 68.1\\
 & \tOne & 83.9 & 76.1 & 70.4 & 69.5 & 62.9 & 72.6\\
 & \tTwo & \textbf{84.3} & 78.9 & \textbf{76.2} & 71.2 & \textbf{69.4} & 76.0\\
 & \tThree & 83.9 & \textbf{79.6} & 75.7 & \textbf{73.4} & 68.6 & \textbf{76.2}\\
\bottomrule
\end{tabular}
\end{table}

\begin{table}[htbp]
\centering\scriptsize\setlength{\tabcolsep}{2pt}
\caption{PopQA accuracy (\%) across QA-k1000 hard-distractor fractions, averaged over
8K--64K.}
\label{tab:qak-popqa}
\begin{tabular}{llccccc|c}
\toprule
Base & Training env. & \multicolumn{5}{c}{$\rho$} & Mean\\
\cmidrule(lr){3-7}
 & & $0$ & $.10$ & $.25$ & $.50$ & $1$ & \\
\midrule
\multirow{4}{*}{Qwen3-4B-Instruct} & \emph{untrained} & 90.4 & 86.6 & 80.5 & 76.9 & 72.4 & 81.4\\
 & \tOne & \textbf{96.9} & 94.2 & \textbf{93.1} & 91.2 & 87.4 & 92.6\\
 & \tTwo & 96.5 & 95.1 & 92.8 & 91.0 & \textbf{87.8} & 92.6\\
 & \tThree & 96.1 & \textbf{95.3} & 92.8 & \textbf{92.1} & \textbf{87.8} & \textbf{92.8}\\
\midrule
\multirow{4}{*}{Qwen3-4B-Thinking} & \emph{untrained} & 95.0 & 92.5 & 87.9 & 85.8 & 80.3 & 88.3\\
 & \tOne & \textbf{96.5} & 94.6 & 91.3 & 89.7 & 85.3 & 91.5\\
 & \tTwo & 96.0 & 94.1 & 92.6 & 91.7 & 87.2 & 92.3\\
 & \tThree & \textbf{96.5} & \textbf{95.5} & \textbf{93.7} & \textbf{92.3} & \textbf{88.6} & \textbf{93.3}\\
\midrule
\multirow{4}{*}{Llama-3.1-8B-Instruct} & \emph{untrained} & 94.5 & 89.6 & 86.0 & 83.5 & 76.2 & 85.9\\
 & \tOne & 95.2 & 90.8 & 88.4 & 85.1 & \textbf{82.2} & 88.3\\
 & \tTwo & \textbf{95.9} & \textbf{93.1} & 89.7 & \textbf{87.1} & 81.8 & \textbf{89.5}\\
 & \tThree & 94.8 & 92.6 & \textbf{89.9} & 87.0 & 82.0 & 89.3\\
\bottomrule
\end{tabular}
\end{table}

\begin{table}[htbp]
\centering\scriptsize\setlength{\tabcolsep}{2pt}
\caption{TriviaQA accuracy (\%) across QA-k1000 hard-distractor fractions, averaged
over 8K--64K.}
\label{tab:qak-triviaqa}
\begin{tabular}{llccccc|c}
\toprule
Base & Training env. & \multicolumn{5}{c}{$\rho$} & Mean\\
\cmidrule(lr){3-7}
 & & $0$ & $.10$ & $.25$ & $.50$ & $1$ & \\
\midrule
\multirow{4}{*}{Qwen3-4B-Instruct} & \emph{untrained} & 81.4 & 76.5 & 75.4 & 73.2 & 69.3 & 75.2\\
 & \tOne & 92.3 & 86.4 & 82.6 & 80.8 & 76.8 & 83.8\\
 & \tTwo & 91.7 & 86.6 & 85.4 & 83.3 & 79.5 & 85.3\\
 & \tThree & \textbf{92.7} & \textbf{89.4} & \textbf{87.1} & \textbf{87.4} & \textbf{81.2} & \textbf{87.5}\\
\midrule
\multirow{4}{*}{Qwen3-4B-Thinking} & \emph{untrained} & 93.3 & 90.8 & 88.3 & 85.2 & 81.7 & 87.9\\
 & \tOne & 92.8 & 86.1 & 84.5 & 79.3 & 76.4 & 83.8\\
 & \tTwo & \textbf{93.4} & 88.5 & 84.3 & 82.1 & 76.9 & 85.0\\
 & \tThree & 91.8 & \textbf{88.5} & \textbf{85.1} & \textbf{84.5} & \textbf{81.1} & \textbf{86.2}\\
\midrule
\multirow{4}{*}{Llama-3.1-8B-Instruct} & \emph{untrained} & 91.0 & 86.7 & 85.2 & 81.1 & 79.9 & 84.8\\
 & \tOne & 90.0 & 81.7 & 78.4 & 75.1 & 69.4 & 78.9\\
 & \tTwo & \textbf{90.4} & 84.1 & \textbf{84.6} & \textbf{79.5} & \textbf{74.5} & \textbf{82.6}\\
 & \tThree & 89.5 & \textbf{86.1} & 82.4 & 77.3 & 73.6 & 81.8\\
\bottomrule
\end{tabular}
\end{table}

\paragraph{Transfer across context length.}
Table~\ref{tab:qak-by-length} marginalizes over $\rho$ while retaining the four
context-length buckets. Accuracy decreases with length for every source and model, but
the benefit of training on Related or Competitive environments remains visible at
64K. Competitive training is strongest in 7 of the 9 source--model means. The two
exceptions are Llama-3.1-8B-Instruct on PopQA and TriviaQA, where Related training
leads by 0.2 and 0.8 points, respectively.

\paragraph{Pooled transfer profile.}
Pooling sources in Table~\ref{tab:qak-merged} makes the interaction with retrieval
difficulty explicit. At $\rho=0$, Competitive and Irrelevant training differ by at most
0.2 points for Qwen3-4B-Instruct and Qwen3-4B-Thinking; at $\rho=1$, the Competitive
advantage grows to 2.8 and 3.9 points. Llama-3.1-8B-Instruct benefits substantially from
both Related and Competitive training, with Related training slightly stronger at the
hardest endpoint. Thus the aggregate pattern supports transfer from structured
competition to retrieval-hard evidence without requiring uniform dominance in every
model--source cell.

\begin{table*}[!tp]
\begin{minipage}[t]{\columnwidth}
\vspace{0pt}
\centering\scriptsize\setlength{\tabcolsep}{2pt}
\caption{QA-k1000 accuracy (\%) by source and context length, with $\rho$ averaged out.}
\label{tab:qak-by-length}
\begin{tabular}{llcccc|c}
\toprule
Base & Training env. & 8K & 16K & 32K & 64K & Mean\\
\midrule
\multicolumn{7}{c}{\textit{Natural Questions}}\\
\midrule
\multirow{4}{*}{Qwen3-4B-Instruct} & \emph{untrained} & 72.2 & 68.9 & 65.8 & 56.9 & 65.9\\
 & \tOne & 80.1 & 77.3 & 75.9 & 71.3 & 76.1\\
 & \tTwo & 80.8 & 78.8 & \textbf{77.4} & 73.2 & 77.5\\
 & \tThree & \textbf{81.1} & \textbf{80.0} & 76.7 & \textbf{74.7} & 78.1\\
\midrule
\multirow{4}{*}{Qwen3-4B-Thinking} & \emph{untrained} & 80.9 & 78.8 & 75.9 & 69.8 & 76.4\\
 & \tOne & 80.5 & 79.0 & 75.7 & 70.1 & 76.3\\
 & \tTwo & \textbf{83.1} & \textbf{81.0} & 77.4 & 73.1 & 78.6\\
 & \tThree & 81.8 & 80.5 & \textbf{79.3} & \textbf{74.2} & 79.0\\
\midrule
\multirow{4}{*}{Llama-3.1-8B-Instruct} & \emph{untrained} & 74.9 & 71.2 & 66.8 & 59.6 & 68.1\\
 & \tOne & 77.6 & 74.9 & 69.6 & 68.2 & 72.6\\
 & \tTwo & 81.3 & 77.9 & \textbf{74.3} & 70.5 & 76.0\\
 & \tThree & \textbf{81.9} & \textbf{78.9} & 72.6 & \textbf{71.5} & 76.2\\
\midrule
\multicolumn{7}{c}{\textit{PopQA}}\\
\midrule
\multirow{4}{*}{Qwen3-4B-Instruct} & \emph{untrained} & 87.5 & 82.9 & 80.0 & 75.0 & 81.4\\
 & \tOne & 94.5 & 93.9 & \textbf{92.3} & \textbf{89.7} & 92.6\\
 & \tTwo & 94.8 & 94.1 & 91.9 & \textbf{89.7} & 92.6\\
 & \tThree & \textbf{95.5} & \textbf{94.3} & 92.2 & 89.4 & 92.8\\
\midrule
\multirow{4}{*}{Qwen3-4B-Thinking} & \emph{untrained} & 92.9 & 90.0 & 87.3 & 82.9 & 88.3\\
 & \tOne & 93.8 & 92.7 & 91.1 & 88.4 & 91.5\\
 & \tTwo & 94.0 & 93.7 & 92.2 & 89.4 & 92.3\\
 & \tThree & \textbf{94.8} & \textbf{94.4} & \textbf{93.3} & \textbf{90.7} & 93.3\\
\midrule
\multirow{4}{*}{Llama-3.1-8B-Instruct} & \emph{untrained} & 90.3 & 87.0 & 85.3 & 81.1 & 85.9\\
 & \tOne & 92.2 & 90.0 & 86.9 & 84.2 & 88.3\\
 & \tTwo & 93.2 & 90.7 & \textbf{88.6} & 85.4 & 89.5\\
 & \tThree & \textbf{93.7} & \textbf{91.2} & 86.0 & \textbf{86.2} & 89.3\\
\midrule
\multicolumn{7}{c}{\textit{TriviaQA}}\\
\midrule
\multirow{4}{*}{Qwen3-4B-Instruct} & \emph{untrained} & 80.2 & 78.9 & 73.3 & 68.3 & 75.2\\
 & \tOne & 88.2 & 86.9 & 82.9 & 77.1 & 83.8\\
 & \tTwo & 88.8 & 87.2 & 84.8 & 80.4 & 85.3\\
 & \tThree & \textbf{91.3} & \textbf{88.8} & \textbf{87.3} & \textbf{82.8} & 87.5\\
\midrule
\multirow{4}{*}{Qwen3-4B-Thinking} & \emph{untrained} & 91.7 & 90.3 & 86.7 & 82.7 & 87.9\\
 & \tOne & 88.5 & 86.8 & 82.5 & 77.5 & 83.8\\
 & \tTwo & 89.3 & 88.2 & 84.4 & 78.3 & 85.0\\
 & \tThree & \textbf{89.9} & \textbf{88.4} & \textbf{86.1} & \textbf{80.4} & 86.2\\
\midrule
\multirow{4}{*}{Llama-3.1-8B-Instruct} & \emph{untrained} & 88.8 & 85.8 & 84.2 & 80.4 & 84.8\\
 & \tOne & 84.1 & 80.6 & 77.2 & 73.8 & 78.9\\
 & \tTwo & \textbf{88.0} & \textbf{84.1} & \textbf{81.5} & \textbf{76.9} & 82.6\\
 & \tThree & 86.7 & 83.8 & 80.5 & 76.2 & 81.8\\
\bottomrule
\end{tabular}
\end{minipage}\hfill
\begin{minipage}[t]{\columnwidth}
\vspace{0pt}
\centering\scriptsize\setlength{\tabcolsep}{2pt}
\caption{QA-k1000 accuracy (\%) by hard-distractor fraction, pooled across the three
sources with question-count weights.}
\label{tab:qak-merged}
\begin{tabular}{llccccc|c}
\toprule
Base & Training env. & \multicolumn{5}{c}{$\rho$} & Mean\\
\cmidrule(lr){3-7}
 & & $0$ & $.10$ & $.25$ & $.50$ & $1$ & \\
\midrule
\multirow{4}{*}{Qwen3-4B-Instruct} & \emph{untrained} & 81.8 & 76.9 & 73.4 & 71.1 & 66.8 & 74.0\\
 & \tOne & 91.0 & 86.4 & 84.0 & 81.7 & 77.3 & 84.1\\
 & \tTwo & 91.2 & 87.2 & 85.2 & 82.7 & 79.0 & 85.0\\
 & \tThree & \textbf{91.2} & \textbf{88.4} & \textbf{85.8} & \textbf{84.6} & \textbf{80.1} & 86.0\\
\midrule
\multirow{4}{*}{Qwen3-4B-Thinking} & \emph{untrained} & 90.0 & 87.2 & 83.7 & 81.2 & 77.8 & 84.0\\
 & \tOne & \textbf{91.4} & 86.7 & 83.8 & 80.3 & 76.5 & 83.8\\
 & \tTwo & 91.2 & 88.1 & \textbf{85.7} & 83.3 & 78.0 & 85.2\\
 & \tThree & 91.2 & \textbf{88.5} & 85.5 & \textbf{84.6} & \textbf{80.4} & 86.1\\
\midrule
\multirow{4}{*}{Llama-3.1-8B-Instruct} & \emph{untrained} & 87.2 & 81.9 & 79.2 & 76.2 & 72.1 & 79.3\\
 & \tOne & 89.6 & 82.8 & 78.9 & 76.5 & 71.4 & 79.9\\
 & \tTwo & \textbf{90.1} & 85.3 & \textbf{83.4} & 79.1 & \textbf{75.2} & 82.6\\
 & \tThree & 89.3 & \textbf{86.0} & 82.6 & \textbf{79.2} & 74.7 & 82.4\\
\bottomrule
\end{tabular}
\par\smallskip
{\normalsize\raggedright
\paragraph{Complete evaluation matrices.}
Tables~\ref{tab:qak-full-nq}--\ref{tab:qak-full-triviaqa} expose every
length-by-$\rho$ cell underlying the marginal summaries above. They allow the effects of
longer contexts and denser retrieved evidence to be inspected jointly rather than
through either one-dimensional average.\par}
\end{minipage}
\end{table*}

\begin{table*}[!tp]
\centering\scriptsize\setlength{\tabcolsep}{2.2pt}
\caption{Natural Questions accuracy (\%) for every QA-k1000 length-by-$\rho$ cell.}
\label{tab:qak-full-nq}
\resizebox{\textwidth}{!}{%
\begin{tabular}{llcccccccccccccccccccc}
\toprule
& & \multicolumn{5}{c}{8K} & \multicolumn{5}{c}{16K} & \multicolumn{5}{c}{32K} & \multicolumn{5}{c}{64K}\\
\cmidrule(lr){3-7}\cmidrule(lr){8-12}\cmidrule(lr){13-17}\cmidrule(lr){18-22}
Base & Env. & $0$ & $.10$ & $.25$ & $.50$ & $1$ & $0$ & $.10$ & $.25$ & $.50$ & $1$ & $0$ & $.10$ & $.25$ & $.50$ & $1$ & $0$ & $.10$ & $.25$ & $.50$ & $1$\\
\midrule
\multirow{4}{*}{Qwen3-Instruct} & \emph{untr.} & 78.4 & 72.1 & 71.2 & 73.4 & 65.8 & 77.0 & 70.7 & 68.9 & 64.9 & 63.1 & 74.8 & 69.8 & 63.5 & 62.6 & 58.1 & 65.8 & 59.5 & 55.9 & 53.6 & 50.0\\
 & \tOne & 82.4 & 81.1 & 82.4 & 78.8 & 75.7 & 83.8 & 79.7 & 77.9 & 73.9 & 71.2 & 84.7 & 79.7 & 73.4 & 73.4 & 68.5 & 85.1 & 74.8 & 72.1 & 67.6 & 56.8\\
 & \tTwo & 85.6 & 81.1 & 81.1 & 78.4 & 77.9 & 84.2 & 82.0 & 79.7 & 75.7 & 72.5 & 86.5 & 80.2 & 78.4 & 74.8 & 67.1 & 86.0 & 77.0 & 71.6 & 68.0 & 63.1\\
 & \tThree & 84.7 & 80.6 & 82.0 & 79.3 & 78.8 & 84.7 & 82.4 & 81.1 & 77.0 & 74.8 & 86.5 & 80.2 & 73.9 & 75.2 & 67.6 & 84.7 & 80.6 & 74.3 & 68.5 & 65.3\\
\midrule
\multirow{4}{*}{Qwen3-Thinking} & \emph{untr.} & 83.8 & 83.3 & 80.6 & 78.4 & 78.4 & 82.9 & 83.3 & 77.9 & 76.1 & 73.9 & 82.0 & 77.9 & 75.7 & 73.4 & 70.3 & 80.2 & 71.2 & 68.5 & 64.4 & 64.9\\
 & \tOne & 85.1 & 82.0 & 81.5 & 78.8 & 74.8 & 85.6 & 81.5 & 79.7 & 76.1 & 72.1 & 84.2 & 82.4 & 75.7 & 71.2 & 64.9 & 86.0 & 72.5 & 67.6 & 63.1 & 61.3\\
 & \tTwo & 85.1 & 84.7 & 85.6 & 81.5 & 78.4 & 85.6 & 84.7 & 84.2 & 76.6 & 73.9 & 83.3 & 82.9 & 79.3 & 75.2 & 66.2 & 84.7 & 75.2 & 71.6 & 72.1 & 61.7\\
 & \tThree & 85.1 & 82.9 & 81.5 & 80.6 & 78.8 & 84.7 & 82.9 & 79.7 & 80.2 & 75.2 & 87.4 & 85.1 & 77.0 & 76.1 & 70.7 & 84.7 & 76.6 & 74.3 & 73.0 & 62.6\\
\midrule
\multirow{4}{*}{Llama-3.1-8B} & \emph{untr.} & 79.7 & 76.1 & 77.0 & 73.0 & 68.5 & 80.2 & 74.3 & 68.0 & 67.1 & 66.2 & 75.2 & 69.8 & 63.5 & 65.3 & 59.9 & 72.1 & 60.8 & 60.4 & 54.5 & 50.5\\
 & \tOne & 82.9 & 77.5 & 79.3 & 76.1 & 72.1 & 84.7 & 80.6 & 70.3 & 70.3 & 68.5 & 83.8 & 73.0 & 66.7 & 68.5 & 56.3 & 84.2 & 73.4 & 65.3 & 63.1 & 55.0\\
 & \tTwo & 86.9 & 83.8 & 79.7 & 78.8 & 77.0 & 84.7 & 84.2 & 77.9 & 72.5 & 70.3 & 82.4 & 77.5 & 74.3 & 70.7 & 66.7 & 83.3 & 70.3 & 73.0 & 62.6 & 63.5\\
 & \tThree & 85.6 & 82.9 & 83.3 & 79.3 & 78.4 & 85.6 & 80.6 & 77.0 & 78.8 & 72.5 & 82.0 & 77.0 & 74.8 & 67.6 & 61.7 & 82.4 & 77.9 & 67.6 & 68.0 & 61.7\\
\bottomrule
\end{tabular}
}
\end{table*}

\begin{table*}[!tp]
\centering\scriptsize\setlength{\tabcolsep}{2.2pt}
\caption{PopQA accuracy (\%) for every QA-k1000 length-by-$\rho$ cell.}
\label{tab:qak-full-popqa}
\resizebox{\textwidth}{!}{%
\begin{tabular}{llcccccccccccccccccccc}
\toprule
& & \multicolumn{5}{c}{8K} & \multicolumn{5}{c}{16K} & \multicolumn{5}{c}{32K} & \multicolumn{5}{c}{64K}\\
\cmidrule(lr){3-7}\cmidrule(lr){8-12}\cmidrule(lr){13-17}\cmidrule(lr){18-22}
Base & Env. & $0$ & $.10$ & $.25$ & $.50$ & $1$ & $0$ & $.10$ & $.25$ & $.50$ & $1$ & $0$ & $.10$ & $.25$ & $.50$ & $1$ & $0$ & $.10$ & $.25$ & $.50$ & $1$\\
\midrule
\multirow{4}{*}{Qwen3-Instruct} & \emph{untr.} & 93.0 & 90.6 & 87.8 & 84.5 & 81.7 & 91.5 & 88.3 & 82.2 & 78.4 & 74.2 & 89.7 & 86.4 & 78.9 & 75.6 & 69.5 & 87.3 & 81.2 & 73.2 & 69.0 & 64.3\\
 & \tOne & 96.2 & 96.2 & 94.4 & 93.4 & 92.0 & 96.7 & 94.8 & 95.8 & 92.5 & 89.7 & 97.7 & 94.8 & 93.0 & 90.1 & 85.9 & 97.2 & 91.1 & 89.2 & 88.7 & 82.2\\
 & \tTwo & 95.8 & 96.2 & 95.3 & 93.9 & 93.0 & 96.2 & 96.2 & 95.3 & 93.4 & 89.2 & 97.2 & 95.3 & 91.1 & 89.7 & 86.4 & 96.7 & 92.5 & 89.7 & 86.8 & 82.6\\
 & \tThree & 95.8 & 96.7 & 95.3 & 95.3 & 94.4 & 96.7 & 96.2 & 94.8 & 93.4 & 90.1 & 96.2 & 94.8 & 93.4 & 90.1 & 86.4 & 95.8 & 93.4 & 87.8 & 89.7 & 80.3\\
\midrule
\multirow{4}{*}{Qwen3-Thinking} & \emph{untr.} & 95.8 & 93.9 & 93.4 & 93.9 & 87.3 & 94.8 & 92.0 & 91.1 & 90.6 & 81.7 & 94.4 & 93.9 & 87.3 & 82.2 & 78.9 & 94.8 & 90.1 & 79.8 & 76.5 & 73.2\\
 & \tOne & 96.2 & 95.8 & 94.4 & 92.5 & 90.1 & 96.2 & 95.3 & 93.9 & 90.6 & 87.3 & 96.7 & 94.8 & 91.5 & 88.3 & 84.0 & 96.7 & 92.5 & 85.5 & 87.3 & 79.8\\
 & \tTwo & 95.3 & 95.3 & 93.9 & 93.9 & 91.5 & 95.8 & 96.2 & 93.9 & 93.4 & 89.2 & 96.2 & 94.4 & 93.4 & 91.1 & 85.9 & 96.7 & 90.6 & 89.2 & 88.3 & 82.2\\
 & \tThree & 95.8 & 96.2 & 94.8 & 94.4 & 93.0 & 96.7 & 95.8 & 94.4 & 94.4 & 90.6 & 96.2 & 96.7 & 93.0 & 92.0 & 88.7 & 97.2 & 93.4 & 92.5 & 88.3 & 82.2\\
\midrule
\multirow{4}{*}{Llama-3.1-8B} & \emph{untr.} & 95.8 & 93.4 & 88.3 & 89.7 & 84.5 & 94.4 & 90.6 & 86.4 & 85.9 & 77.9 & 93.9 & 88.7 & 87.3 & 81.7 & 74.7 & 93.9 & 85.5 & 82.2 & 76.5 & 67.6\\
 & \tOne & 94.4 & 95.3 & 92.5 & 91.5 & 87.3 & 95.3 & 90.6 & 90.6 & 87.8 & 85.5 & 95.8 & 89.2 & 86.4 & 82.2 & 81.2 & 95.3 & 88.3 & 84.0 & 78.9 & 74.7\\
 & \tTwo & 96.2 & 95.8 & 93.0 & 92.5 & 88.7 & 95.3 & 93.9 & 90.6 & 88.7 & 85.0 & 96.2 & 90.6 & 90.1 & 85.9 & 80.3 & 95.8 & 92.0 & 85.0 & 81.2 & 73.2\\
 & \tThree & 95.3 & 94.8 & 94.4 & 93.0 & 91.1 & 94.8 & 93.4 & 91.5 & 91.5 & 84.5 & 94.8 & 91.5 & 86.8 & 80.3 & 76.5 & 94.4 & 90.6 & 86.8 & 83.1 & 76.1\\
\bottomrule
\end{tabular}
}
\end{table*}

\begin{table*}[!tp]
\centering\scriptsize\setlength{\tabcolsep}{2.2pt}
\caption{TriviaQA accuracy (\%) for every QA-k1000 length-by-$\rho$ cell.}
\label{tab:qak-full-triviaqa}
\resizebox{\textwidth}{!}{%
\begin{tabular}{llcccccccccccccccccccc}
\toprule
& & \multicolumn{5}{c}{8K} & \multicolumn{5}{c}{16K} & \multicolumn{5}{c}{32K} & \multicolumn{5}{c}{64K}\\
\cmidrule(lr){3-7}\cmidrule(lr){8-12}\cmidrule(lr){13-17}\cmidrule(lr){18-22}
Base & Env. & $0$ & $.10$ & $.25$ & $.50$ & $1$ & $0$ & $.10$ & $.25$ & $.50$ & $1$ & $0$ & $.10$ & $.25$ & $.50$ & $1$ & $0$ & $.10$ & $.25$ & $.50$ & $1$\\
\midrule
\multirow{4}{*}{Qwen3-Instruct} & \emph{untr.} & 86.4 & 79.8 & 79.3 & 81.3 & 74.2 & 84.3 & 81.3 & 76.8 & 76.8 & 75.2 & 79.3 & 74.2 & 74.8 & 71.7 & 66.7 & 75.8 & 70.7 & 70.7 & 63.1 & 61.1\\
 & \tOne & 93.9 & 90.9 & 85.9 & 87.9 & 82.3 & 91.9 & 88.4 & 87.4 & 81.8 & 84.8 & 93.9 & 85.3 & 79.8 & 79.8 & 75.8 & 89.4 & 80.8 & 77.3 & 73.7 & 64.1\\
 & \tTwo & 92.4 & 88.4 & 89.4 & 85.3 & 88.4 & 90.9 & 88.4 & 87.4 & 86.9 & 82.3 & 92.4 & 86.4 & 84.8 & 82.8 & 77.8 & 90.9 & 83.3 & 79.8 & 78.3 & 69.7\\
 & \tThree & 93.9 & 92.9 & 90.4 & 90.9 & 88.4 & 93.4 & 90.4 & 88.9 & 88.4 & 82.8 & 90.9 & 88.4 & 86.9 & 89.9 & 80.3 & 92.4 & 85.9 & 82.3 & 80.3 & 73.2\\
\midrule
\multirow{4}{*}{Qwen3-Thinking} & \emph{untr.} & 96.0 & 92.4 & 92.4 & 89.4 & 88.4 & 94.4 & 93.4 & 89.9 & 87.4 & 86.4 & 91.9 & 88.4 & 85.9 & 85.3 & 81.8 & 90.9 & 88.9 & 84.8 & 78.8 & 70.2\\
 & \tOne & 93.9 & 91.9 & 90.4 & 84.8 & 81.3 & 93.4 & 87.4 & 86.4 & 83.3 & 83.3 & 92.4 & 85.3 & 82.8 & 77.3 & 74.8 & 91.4 & 79.8 & 78.3 & 71.7 & 66.2\\
 & \tTwo & 93.4 & 92.4 & 88.9 & 87.4 & 84.3 & 92.9 & 90.4 & 87.4 & 86.9 & 83.3 & 94.4 & 88.4 & 83.3 & 81.3 & 74.8 & 92.9 & 82.8 & 77.8 & 72.7 & 65.2\\
 & \tThree & 92.9 & 92.9 & 88.4 & 90.4 & 84.8 & 91.9 & 89.9 & 86.4 & 88.4 & 85.3 & 91.4 & 87.9 & 85.9 & 84.8 & 80.3 & 90.9 & 83.3 & 79.8 & 74.2 & 73.7\\
\midrule
\multirow{4}{*}{Llama-3.1-8B} & \emph{untr.} & 93.4 & 90.9 & 89.4 & 84.8 & 85.3 & 91.4 & 86.9 & 89.4 & 82.3 & 78.8 & 89.9 & 88.4 & 83.3 & 79.8 & 79.8 & 89.4 & 80.8 & 78.8 & 77.3 & 75.8\\
 & \tOne & 90.9 & 85.9 & 83.3 & 82.3 & 78.3 & 90.9 & 83.3 & 79.8 & 74.8 & 74.2 & 88.9 & 81.3 & 77.3 & 72.7 & 65.7 & 89.4 & 76.3 & 73.2 & 70.7 & 59.6\\
 & \tTwo & 92.4 & 87.9 & 89.9 & 85.9 & 83.8 & 89.9 & 84.8 & 86.9 & 82.3 & 76.8 & 89.4 & 81.8 & 82.8 & 79.8 & 73.7 & 89.9 & 81.8 & 78.8 & 70.2 & 63.6\\
 & \tThree & 91.9 & 90.4 & 84.8 & 85.9 & 80.3 & 90.9 & 88.9 & 85.3 & 76.8 & 77.3 & 87.9 & 83.8 & 82.3 & 75.8 & 72.7 & 87.4 & 81.3 & 77.3 & 70.7 & 64.1\\
\bottomrule
\end{tabular}
}
\end{table*}

\begin{table*}[!tp]
\centering
\scriptsize
\setlength{\tabcolsep}{3pt}
\caption{QA-k1000 external-competitor accuracy (\%) by competitive dose (K tokens), averaged over 8K--64K. The four distractor families are mixed within one block of the stated size; the two halves differ only in the passages that fill the remaining context. Bold marks the strongest fine-tuned recipe in each column.}
\label{tab:dfam-dose}
\begin{tabular}{llcccccc|cccccc}
\toprule
 &  & \multicolumn{6}{c}{Irrelevant background} & \multicolumn{6}{c}{Related background}\\
\cmidrule(lr){3-8}\cmidrule(lr){9-14}
Base & Training env. & .5 & 1 & 2 & 3 & 4 & mean & .5 & 1 & 2 & 3 & 4 & mean\\
\midrule
\multirow{4}{*}{Qwen3-4B-Instruct} & \emph{untrained} & 52.5 & 51.3 & 53.3 & 52.9 & 51.1 & 52.2 & 48.2 & 47.5 & 50.0 & 51.0 & 48.2 & 49.0\\
 & \tOne & 66.2 & 67.5 & 68.5 & 70.4 & 68.9 & 68.3 & 60.7 & 58.6 & 61.8 & 62.1 & 61.8 & 61.0\\
 & \tTwo & 68.0 & 70.5 & 69.9 & 67.0 & 67.7 & 68.6 & 59.1 & 59.7 & \textbf{62.3} & 62.3 & 61.1 & 60.9\\
 & \tThree & \textbf{71.7} & \textbf{71.0} & \textbf{72.6} & \textbf{73.2} & \textbf{74.7} & \textbf{72.6} & \textbf{65.0} & \textbf{65.0} & \textbf{62.3} & \textbf{67.2} & \textbf{63.9} & \textbf{64.7}\\
\midrule
\multirow{4}{*}{Qwen3-4B-Thinking} & \emph{untrained} & 67.2 & 67.8 & 67.7 & 67.2 & 67.4 & 67.5 & 61.6 & 61.5 & 62.3 & 62.7 & 62.9 & 62.2\\
 & \tOne & 65.0 & 65.0 & 65.1 & 65.8 & 66.7 & 65.5 & 58.9 & 59.2 & 59.6 & 60.4 & 61.0 & 59.8\\
 & \tTwo & 68.0 & 67.7 & 68.5 & 69.9 & 69.1 & 68.6 & 60.8 & 61.8 & 61.1 & 61.6 & 60.7 & 61.2\\
 & \tThree & \textbf{71.3} & \textbf{72.3} & \textbf{71.5} & \textbf{73.4} & \textbf{73.7} & \textbf{72.5} & \textbf{63.5} & \textbf{64.8} & \textbf{65.3} & \textbf{65.8} & \textbf{66.6} & \textbf{65.2}\\
\midrule
\multirow{4}{*}{Llama-3.1-8B-Instruct} & \emph{untrained} & 49.2 & 45.5 & 47.9 & 46.5 & 47.3 & 47.3 & 45.2 & 46.0 & 41.9 & 45.4 & 44.1 & 44.5\\
 & \tOne & 65.4 & 64.2 & 62.9 & 61.5 & 61.6 & 63.1 & 55.4 & 56.1 & 58.1 & 56.5 & 56.2 & 56.5\\
 & \tTwo & 65.8 & 64.8 & 62.1 & 58.6 & 58.0 & 61.8 & 58.4 & 58.3 & 55.3 & 56.0 & 53.0 & 56.2\\
 & \tThree & \textbf{72.9} & \textbf{69.3} & \textbf{74.2} & \textbf{72.3} & \textbf{72.1} & \textbf{72.2} & \textbf{62.9} & \textbf{62.7} & \textbf{61.8} & \textbf{65.0} & \textbf{63.1} & \textbf{63.1}\\
\bottomrule
\end{tabular}
\end{table*}

\begin{table*}[!tp]
\centering
\scriptsize
\setlength{\tabcolsep}{3pt}
\caption{QA-k1000 external-competitor accuracy (\%) by context length, averaged over the five competitive doses. Bold marks the strongest fine-tuned recipe in each column.}
\label{tab:dfam-length}
\begin{tabular}{llcccc|cccc}
\toprule
 &  & \multicolumn{4}{c}{Irrelevant background} & \multicolumn{4}{c}{Related background}\\
\cmidrule(lr){3-6}\cmidrule(lr){7-10}
Base & Training env. & 8K & 16K & 32K & 64K & 8K & 16K & 32K & 64K\\
\midrule
\multirow{4}{*}{Qwen3-4B-Instruct} & \emph{untrained} & 60.9 & 56.6 & 48.0 & 43.4 & 57.7 & 53.8 & 46.9 & 37.6\\
 & \tOne & 72.9 & 70.6 & 66.5 & 63.3 & 67.6 & 64.1 & 58.3 & 53.9\\
 & \tTwo & 72.6 & 69.6 & 67.1 & 65.2 & 66.9 & 64.1 & 58.5 & 54.1\\
 & \tThree & \textbf{76.4} & \textbf{72.7} & \textbf{72.0} & \textbf{69.4} & \textbf{70.8} & \textbf{66.9} & \textbf{63.2} & \textbf{57.7}\\
\midrule
\multirow{4}{*}{Qwen3-4B-Thinking} & \emph{untrained} & 74.5 & 70.8 & 65.9 & 58.6 & 71.8 & 68.4 & 57.3 & 51.2\\
 & \tOne & 72.7 & 68.0 & 63.9 & 57.3 & 68.0 & 63.8 & 55.8 & 51.6\\
 & \tTwo & 73.5 & 69.9 & 67.8 & 63.3 & 67.4 & 65.4 & 58.2 & 53.9\\
 & \tThree & \textbf{75.9} & \textbf{73.9} & \textbf{71.3} & \textbf{68.7} & \textbf{71.1} & \textbf{70.7} & \textbf{61.9} & \textbf{57.1}\\
\midrule
\multirow{4}{*}{Llama-3.1-8B-Instruct} & \emph{untrained} & 56.7 & 49.7 & 43.3 & 39.5 & 52.4 & 46.9 & 40.1 & 38.7\\
 & \tOne & 68.4 & 65.6 & 60.6 & 57.8 & 63.7 & 62.2 & 52.5 & 47.5\\
 & \tTwo & 67.3 & 63.3 & 60.3 & 56.6 & 63.4 & 60.8 & 54.0 & 46.6\\
 & \tThree & \textbf{74.9} & \textbf{72.9} & \textbf{71.2} & \textbf{69.7} & \textbf{68.3} & \textbf{67.1} & \textbf{59.6} & \textbf{57.3}\\
\bottomrule
\end{tabular}
\end{table*}

\FloatBarrier
\subsection{RQ3: Scaling instance and environment diversity{} (\S\ref{sec:rq4})}
\label{app:rq3-results}

\paragraph{Contents.}
Tables~\ref{tab:grid-v1-t3}--\ref{tab:grid-v1-t1} report the one-epoch grid on
the Competitive, Related, and Irrelevant tiers; Table~\ref{tab:grid-v1-qak} reports its
QA-k1000 transfer. Table~\ref{tab:isoquant} isolates matched-row comparisons between
instance and environment diversity. Figure~\ref{fig:nk} in the main paper summarizes the
Competitive-tier grid.

\paragraph{Grid protocol.}
The grid uses Qwen3-4B-Instruct-2507 for one epoch with global batch 32 and a
$6\!\times\!10^{-6}$ cosine learning-rate schedule with 3\% warmup. The instance axis
is $N\in\{600,900,1200\}$ and the environment axis is $K\in\{1,2,4,8\}$ independently
materialized Competitive environments per instance. Both axes are nested, so moving to
a larger $N$ or $K$ adds data without replacing the smaller subset. The number of rows
and optimizer steps therefore grows with either axis; this grid characterizes data
scaling rather than fixed-budget efficiency.

\paragraph{Controlled-benchmark results.}
The strongest environment-diversity gains occur on the Competitive tier, but the same
ordering is visible on the easier tiers. At $N{=}600$, increasing $K$ from 1 to 8 adds
17.3 points on Competitive inputs, 12.0 on Related inputs, and 10.0 on Irrelevant
inputs. At $N{=}1200$, the corresponding gains are 4.9, 3.5, and 1.0 points. Thus the
increment from additional environments contracts as instance diversity grows, while
remaining concentrated on the evidence condition that the environments were designed
to vary.

\begin{table}[htbp]
\centering\footnotesize\setlength{\tabcolsep}{3pt}
\caption{$N\times K$ grid evaluated on Competitive inputs (accuracy, \%).}
\label{tab:grid-v1-t3}
\begin{tabular}{llrrcccc|c}
\toprule
$N$ & $K$ & Rows & Steps & 8K & 16K & 32K & 64K & Mean\\
\midrule
\multirow{4}{*}{600} & 1 & 600 & 18 & 81.3 & 74.5 & 62.2 & 44.8 & 65.7\\
 & 2 & 1200 & 37 & 87.5 & 82.7 & 78.0 & 69.3 & 79.4\\
 & 4 & 2400 & 75 & 86.3 & 85.3 & 81.2 & 77.3 & 82.5\\
 & 8 & 4800 & 150 & 87.8 & 85.5 & 83.2 & 75.7 & 83.0\\
\midrule
\multirow{4}{*}{900} & 1 & 900 & 28 & 84.5 & 80.3 & 75.3 & 64.5 & 76.2\\
 & 2 & 1800 & 56 & 86.0 & 84.3 & 79.5 & 71.0 & 80.2\\
 & 4 & 3600 & 112 & 86.5 & 85.0 & 82.7 & 76.5 & 82.7\\
 & 8 & 7200 & 225 & 86.2 & 86.3 & 85.0 & 80.8 & 84.6\\
\midrule
\multirow{4}{*}{1200} & 1 & 1200 & 37 & 86.0 & 84.0 & 81.2 & 68.8 & 80.0\\
 & 2 & 2400 & 75 & 85.8 & 85.3 & 84.0 & 75.3 & 82.6\\
 & 4 & 4800 & 150 & 88.3 & 87.3 & 84.3 & 80.0 & 85.0\\
 & 8 & 9600 & 300 & 86.0 & 84.7 & 85.8 & 83.0 & 84.9\\
\bottomrule
\end{tabular}
\end{table}

\begin{table}[htbp]
\centering\footnotesize\setlength{\tabcolsep}{3pt}
\caption{$N\times K$ grid evaluated on Related inputs (accuracy, \%).}
\label{tab:grid-v1-t2}
\begin{tabular}{llrrcccc|c}
\toprule
$N$ & $K$ & Rows & Steps & 8K & 16K & 32K & 64K & Mean\\
\midrule
\multirow{4}{*}{600} & 1 & 600 & 18 & 84.7 & 79.2 & 69.8 & 58.8 & 73.1\\
 & 2 & 1200 & 37 & 86.3 & 84.8 & 82.0 & 76.0 & 82.3\\
 & 4 & 2400 & 75 & 87.8 & 88.3 & 84.5 & 80.5 & 85.3\\
 & 8 & 4800 & 150 & 86.8 & 88.2 & 83.7 & 82.0 & 85.2\\
\midrule
\multirow{4}{*}{900} & 1 & 900 & 28 & 86.8 & 85.5 & 83.3 & 72.2 & 82.0\\
 & 2 & 1800 & 56 & 88.8 & 84.3 & 81.8 & 79.2 & 83.5\\
 & 4 & 3600 & 112 & 88.3 & 88.7 & 85.7 & 83.5 & 86.5\\
 & 8 & 7200 & 225 & 90.2 & 89.8 & 85.7 & 82.5 & 87.0\\
\midrule
\multirow{4}{*}{1200} & 1 & 1200 & 37 & 88.2 & 87.0 & 83.0 & 76.3 & 83.6\\
 & 2 & 2400 & 75 & 88.3 & 87.2 & 85.2 & 81.2 & 85.5\\
 & 4 & 4800 & 150 & 88.2 & 88.3 & 86.8 & 83.7 & 86.8\\
 & 8 & 9600 & 300 & 88.7 & 89.0 & 85.8 & 84.8 & 87.1\\
\bottomrule
\end{tabular}
\end{table}

\begin{table}[htbp]
\centering\footnotesize\setlength{\tabcolsep}{3pt}
\caption{$N\times K$ grid evaluated on Irrelevant inputs (accuracy, \%).}
\label{tab:grid-v1-t1}
\begin{tabular}{llrrcccc|c}
\toprule
$N$ & $K$ & Rows & Steps & 8K & 16K & 32K & 64K & Mean\\
\midrule
\multirow{4}{*}{600} & 1 & 600 & 18 & 91.0 & 86.2 & 77.2 & 67.2 & 80.4\\
 & 2 & 1200 & 37 & 92.2 & 91.3 & 87.8 & 82.8 & 88.5\\
 & 4 & 2400 & 75 & 93.8 & 93.2 & 89.7 & 84.7 & 90.3\\
 & 8 & 4800 & 150 & 93.2 & 91.8 & 90.2 & 86.5 & 90.4\\
\midrule
\multirow{4}{*}{900} & 1 & 900 & 28 & 95.2 & 93.0 & 85.5 & 79.5 & 88.3\\
 & 2 & 1800 & 56 & 92.8 & 90.8 & 88.2 & 82.7 & 88.6\\
 & 4 & 3600 & 112 & 92.8 & 92.2 & 90.5 & 85.8 & 90.3\\
 & 8 & 7200 & 225 & 94.0 & 93.5 & 89.7 & 87.2 & 91.1\\
\midrule
\multirow{4}{*}{1200} & 1 & 1200 & 37 & 93.5 & 91.2 & 90.5 & 83.7 & 89.7\\
 & 2 & 2400 & 75 & 93.2 & 89.8 & 90.7 & 85.7 & 89.8\\
 & 4 & 4800 & 150 & 93.7 & 93.3 & 90.5 & 86.2 & 90.9\\
 & 8 & 9600 & 300 & 93.2 & 94.0 & 89.0 & 86.5 & 90.7\\
\bottomrule
\end{tabular}
\end{table}

\paragraph{QA-k1000 transfer.}
Table~\ref{tab:grid-v1-qak} evaluates the same checkpoints on QA-k1000 Natural
Questions. Increasing $K$ is most beneficial when instance diversity is low: the mean
gain from $K{=}1$ to $K{=}8$ is 11.6 points at $N{=}600$, compared with 2.1 at
$N{=}1200$. At the retrieval-hard endpoint $\rho=1$, the corresponding gains are 15.8
and 3.9 points. The largest increments therefore occur where the model has seen fewer
distinct questions and the evaluation context contains more related evidence.

\begin{table}[htbp]
\centering\footnotesize\setlength{\tabcolsep}{2.5pt}
\caption{QA-k1000 Natural Questions transfer for the $N\times K$ grid
(accuracy, \%).}
\label{tab:grid-v1-qak}
\begin{tabular}{llrcccc|ccc}
\toprule
$N$ & $K$ & Rows & 8K & 16K & 32K & 64K & Mean & $\rho{=}0$ & $\rho{=}1$\\
\midrule
\multirow{4}{*}{600} & 1 & 600 & 76.5 & 70.5 & 60.5 & 52.2 & 64.9 & 79.4 & 54.2\\
 & 2 & 1200 & 77.8 & 75.0 & 72.2 & 67.6 & 73.2 & 82.2 & 64.6\\
 & 4 & 2400 & 78.6 & 76.4 & 72.5 & 69.0 & 74.1 & 82.5 & 64.4\\
 & 8 & 4800 & 80.7 & 77.9 & 76.2 & 71.2 & 76.5 & 83.3 & 70.0\\
\midrule
\multirow{4}{*}{900} & 1 & 900 & 79.0 & 75.9 & 68.0 & 65.9 & 72.2 & 84.6 & 62.5\\
 & 2 & 1800 & 77.6 & 77.0 & 73.3 & 68.9 & 74.2 & 82.7 & 65.2\\
 & 4 & 3600 & 79.6 & 79.3 & 74.7 & 71.2 & 76.2 & 83.1 & 69.9\\
 & 8 & 7200 & 80.4 & 77.7 & 75.1 & 70.7 & 76.0 & 82.4 & 68.2\\
\midrule
\multirow{4}{*}{1200} & 1 & 1200 & 80.3 & 76.3 & 73.3 & 68.8 & 74.7 & 84.2 & 66.6\\
 & 2 & 2400 & 79.5 & 77.3 & 74.6 & 69.3 & 75.2 & 83.2 & 67.7\\
 & 4 & 4800 & 80.5 & 78.3 & 75.3 & 70.5 & 76.1 & 83.0 & 68.8\\
 & 8 & 9600 & 80.8 & 79.4 & 75.0 & 72.1 & 76.8 & 83.8 & 70.5\\
\bottomrule
\end{tabular}
\end{table}

\paragraph{Matched-row allocation.}
Table~\ref{tab:isoquant} compares cells with the same number of rows and optimizer
steps, assigning the additional rows either to more QA instances or to more environments
per instance. Here $\Delta$ is the accuracy of the more-environments cell minus that of
the more-instances cell. Its sign is mildly negative, with all three Competitive-tier
differences within two points. The matched-budget evidence therefore does not establish
that either diversity axis is uniformly more valuable; the robust result from the nested
grid is that adding environments remains useful as instance diversity increases.

\begin{table}[htbp]
\centering\scriptsize\setlength{\tabcolsep}{2pt}
\caption{Matched-row comparisons between instance and environment diversity.
$\Delta$ denotes more environments minus more instances (accuracy points).}
\label{tab:isoquant}
\begin{tabular}{rllrccc|c}
\toprule
Rows & More inst. & More env. & Steps & \multicolumn{3}{c}{\tThree{} acc.\ (\%)} & QA-k1000\\
\cmidrule(lr){5-7}\cmidrule(lr){8-8}
 & & & & inst. & env. & $\Delta$ & $\Delta$\\
\midrule
1200 & 1200$\times$1 & 600$\times$2 & 37 & 80.0 & 79.4 & -0.6 & -1.5\\
2400 & 1200$\times$2 & 600$\times$4 & 75 & 82.6 & 82.5 & -0.1 & -1.0\\
4800 & 1200$\times$4 & 600$\times$8 & 150 & 85.0 & 83.0 & -2.0 & +0.4\\
\bottomrule
\end{tabular}
\end{table}

\subsection{RQ4: Fixed-budget training allocation{} (\S\ref{sec:rq5})}
\label{app:rq4-results}

\paragraph{Contents.}
The training-composition summary below defines the four fixed-budget arms.
Table~\ref{tab:ab1-controlled} reports the complete controlled-benchmark matrix,
Table~\ref{tab:ab1-qak-by-source} resolves QA-k1000 transfer by source and
hard-distractor fraction $\rho$, and Table~\ref{tab:ab1-qak-by-length} gives the
complementary context-length view. Figure~\ref{fig:dose} in the main paper summarizes
these results. A final provenance summary relates this ablation to the RQ1 and RQ3
training runs.

\paragraph{Training distributions.}
All four arms use the same 5,276 matched question--length units, 15,828 rows, 494
optimizer steps, and context-token budget. They differ only in how that budget is
allocated: Comp, Rel, and Irr draw exclusively from one environment, whereas Mix draws
from all three in equal proportions.

\begin{center}
\small
\begin{tabularx}{\columnwidth}{@{}lX@{}}
\toprule
Arm & Upsampled training composition \\
\midrule
Comp & Competitive only \\
Rel & Related only \\
Irr & Irrelevant only \\
Mix & Irrelevant, Related, and Competitive in equal proportions \\
\bottomrule
\end{tabularx}
\end{center}

\begin{table}[htbp]
\centering\footnotesize\setlength{\tabcolsep}{3pt}
\caption{Fixed-budget training allocation on the controlled benchmark (accuracy, \%).}
\label{tab:ab1-controlled}
\begin{tabular}{lcccc|c}
\toprule
Training distribution & 8K & 16K & 32K & 64K & Mean\\
\midrule
\multicolumn{6}{l}{\textit{Competitive test environment}}\\
Comp & \textbf{93.2} & \textbf{91.7} & \textbf{91.8} & \textbf{88.8} & \textbf{91.4}\\
Mix & 90.2 & 89.7 & \textbf{91.8} & 84.8 & 89.1\\
Rel & 87.2 & 86.7 & 86.5 & 82.7 & 85.8\\
Irr & 86.3 & 85.3 & 84.3 & 79.0 & 83.7\\
\midrule
\multicolumn{6}{l}{\textit{Related test environment}}\\
Comp & \textbf{92.8} & \textbf{92.2} & 91.2 & \textbf{89.5} & \textbf{91.4}\\
Mix & 90.7 & 91.3 & 89.7 & 88.3 & 90.0\\
Rel & 92.7 & 90.7 & 90.8 & 89.2 & 90.8\\
Irr & 92.5 & 92.0 & \textbf{91.5} & 89.2 & 91.3\\
\midrule
\multicolumn{6}{l}{\textit{Irrelevant test environment}}\\
Comp & 96.5 & 95.0 & 92.8 & 92.0 & 94.1\\
Mix & 96.3 & 95.5 & 94.3 & 91.0 & 94.3\\
Rel & 95.7 & 95.0 & 94.5 & 91.5 & 94.2\\
Irr & \textbf{97.2} & \textbf{96.7} & \textbf{94.7} & \textbf{93.2} & \textbf{95.4}\\
\bottomrule
\end{tabular}
\end{table}

\paragraph{Controlled-benchmark allocation.}
Table~\ref{tab:ab1-controlled} shows where concentrated Competitive supervision pays
off. Comp attains the highest Competitive accuracy at every length and improves the
four-length mean by 2.3 points over Mix, 5.6 over Rel, and 7.7 over Irr. The separation
is smaller on Related inputs, while Irr remains strongest on Irrelevant inputs. Thus the
fixed-budget advantage tracks the evidence environment on which the budget is
concentrated, rather than appearing as a uniform accuracy shift.

\paragraph{Transfer across retrieval difficulty.}
Table~\ref{tab:ab1-qak-by-source} resolves transfer along QA-k1000's independent
retrieval axis. Comp is strongest at $\rho=1$ on all three sources. Its margin over Mix
at that endpoint is 1.7 points on Natural Questions, 1.6 on PopQA, and 3.8 on TriviaQA,
whereas the recipes are closer at $\rho=0$. The benefit of Competitive allocation
therefore grows when the external context contains a larger fraction of related
retrieved passages.

\begin{table}[htbp]
\centering\footnotesize\setlength{\tabcolsep}{3pt}
\caption{QA-k1000 accuracy (\%) by source and hard-distractor fraction under the
fixed-budget training allocations, averaged over 8K--64K.}
\label{tab:ab1-qak-by-source}
\begin{tabular}{lccccc|c}
\toprule
Training distribution & \multicolumn{5}{c}{$\rho$} & Mean\\
\cmidrule(lr){2-6}
 & $0$ & $.10$ & $.25$ & $.50$ & $1$ & \\
\midrule
\multicolumn{7}{l}{\textit{Natural Questions}}\\
Comp & \textbf{86.5} & 81.6 & 77.6 & \textbf{75.8} & \textbf{74.2} & 79.1\\
Mix & 84.8 & 81.8 & 77.6 & 75.3 & 72.5 & 78.4\\
Rel & 85.4 & \textbf{82.4} & \textbf{80.6} & 75.1 & 73.2 & \textbf{79.3}\\
Irr & 85.8 & 80.7 & 78.0 & 75.0 & 72.0 & 78.3\\
\midrule
\multicolumn{7}{l}{\textit{PopQA}}\\
Comp & 96.5 & \textbf{95.5} & 93.0 & 91.7 & \textbf{89.6} & 93.2\\
Mix & 96.6 & 95.0 & 93.5 & 91.0 & 88.0 & 92.8\\
Rel & 96.8 & 95.2 & 93.7 & \textbf{91.9} & 89.1 & \textbf{93.3}\\
Irr & \textbf{96.9} & 95.1 & \textbf{93.8} & 91.6 & 87.7 & 93.0\\
\midrule
\multicolumn{7}{l}{\textit{TriviaQA}}\\
Comp & 92.8 & \textbf{91.4} & \textbf{90.3} & \textbf{87.8} & \textbf{84.6} & \textbf{89.4}\\
Mix & 92.5 & 89.1 & 88.0 & 84.5 & 80.8 & 87.0\\
Rel & 93.3 & 89.8 & 88.9 & 86.9 & 82.1 & 88.2\\
Irr & \textbf{94.4} & 89.4 & 86.4 & 84.2 & 80.4 & 87.0\\
\bottomrule
\end{tabular}
\end{table}

\paragraph{Length-resolved transfer.}
Table~\ref{tab:ab1-qak-by-length} shows that the source-level conclusions are not driven
by a single context length. Comp leads Mix in seven of the eight Natural Questions and
TriviaQA length cells, with the largest separation on TriviaQA at 64K (3.4 points).
PopQA remains
near ceiling and the four allocations are correspondingly close. Rel slightly exceeds
Comp in the PopQA mean and in the Natural Questions mean, while Comp is strongest on
TriviaQA, matching the source-specific variation visible along $\rho$.

\begin{table}[htbp]
\centering\footnotesize\setlength{\tabcolsep}{3pt}
\caption{QA-k1000 accuracy (\%) by source and context length under the fixed-budget
training allocations, with $\rho$ averaged out.}
\label{tab:ab1-qak-by-length}
\begin{tabular}{lcccc|c}
\toprule
Training distribution & 8K & 16K & 32K & 64K & Mean\\
\midrule
\multicolumn{6}{c}{\textit{Natural Questions}}\\
\midrule
Comp & 82.4 & 79.2 & 78.9 & 76.0 & 79.1\\
Mix & 82.1 & 79.5 & 77.6 & 74.5 & 78.4\\
Rel & 82.1 & 80.2 & 79.7 & 75.4 & 79.3\\
Irr & 81.2 & 79.8 & 77.6 & 74.7 & 78.3\\
\midrule
\multicolumn{6}{c}{\textit{PopQA}}\\
\midrule
Comp & 95.2 & 94.6 & 93.0 & 90.1 & 93.2\\
Mix & 94.4 & 94.0 & 93.1 & 89.9 & 92.8\\
Rel & 95.0 & 94.0 & 93.1 & 91.3 & 93.3\\
Irr & 94.6 & 93.5 & 92.9 & 91.0 & 93.0\\
\midrule
\multicolumn{6}{c}{\textit{TriviaQA}}\\
\midrule
Comp & 92.1 & 90.8 & 88.8 & 85.8 & 89.4\\
Mix & 89.8 & 89.6 & 86.2 & 82.4 & 87.0\\
Rel & 91.9 & 90.2 & 87.6 & 83.0 & 88.2\\
Irr & 89.6 & 89.7 & 85.9 & 82.7 & 87.0\\
\bottomrule
\end{tabular}
\end{table}

\paragraph{Cross-experiment training provenance.}
The following summary distinguishes the matched RQ1 recipes, the nested RQ3 grids, and
the fixed-budget RQ4 allocation. It also records the number of training cells and the
optimization exposure associated with each experiment.

\begin{center}
\small
\begin{tabularx}{\columnwidth}{@{}llX@{}}
\toprule
Experiment & Cells & Data and checkpoints\\
\midrule
\S\ref{sec:rq2} \competitive{} SFT & $3\times3$ &
3 bases $\times$ \{\tOne, \tTwo, \tThree\}, one epoch\\
\S\ref{sec:rq4} grid & $12$ &
$N\in\{600,900,1200\}\times K\in\{1,2,4,8\}$, one epoch, 18--300 steps\\
\S\ref{sec:rq5} budget allocation & $4$ &
15{,}828 rows per arm over 5{,}276 matched units, 494 steps\\
\bottomrule
\end{tabularx}
\end{center}

All grid and ablation cells use Qwen3-4B-Instruct-2507 with global batch 32 and
lr $6\!\times\!10^{-6}$ (cosine, 3\% warmup); no cell was tuned individually. Nesting of
both grid axes was verified by an identifier-level subset test over the generated
training files. The eligible QA pool---instances carrying at least eight
quality-checked environments---contains 1{,}806 items, which bounds the $N$ axis.

%% file: sections/appendix_supplementary_experiments.tex
\section{Supplementary Experiments and Analyses}
\label{app:supplementary-experiments}

\subsection{Additional human audits}
\label{app:rebuttal-audit}

We applied the two criteria in Appendix~\ref{ssec:human-validation} (answer preservation and
competitor strength) to two targeted samples. Of 20 Competitive benchmark cases answered
incorrectly by Qwen3-4B-Instruct, 17 (85\%) passed both criteria. Of 20 training-side
examples with correct teacher answers, all 20 passed both criteria. Both audits are conditional on the selection criteria above. The failure-case audit
does not estimate the paired accuracy gap on a human-verified subset.

\subsection{Teacher-response length matching}
\label{app:rebuttal-length}

We retrained Qwen3-4B-Instruct on 2,255 QA instances shared across all three training
environments. For each instance, the longest teacher response was at most 1.2 times the
length of the shortest. Mean teacher-response lengths were 225.6, 227.4, and 232.9 tokens
for Irrelevant, Related, and Competitive training, respectively. The three arms used the
same training configuration and were evaluated with three independent decoding runs on
the original 600 questions at 8K, 16K, 32K, and 64K.

\begin{table}[!htbp]

\centering
\footnotesize
\setlength{\tabcolsep}{1.5pt}
\caption{Competitive-test accuracy (\%, mean $\pm$ standard deviation across three decoding
runs) after matching teacher-response lengths. The last row gives differences in
percentage points.}
\label{tab:rebuttal-length}
\begin{tabular}{@{}lrrrr@{}}
\toprule
Training arm & 8K & 16K & 32K & 64K \\
\midrule
Irr & $81.9\pm0.7$ & $78.9\pm1.7$ & $74.9\pm1.0$ & $67.4\pm0.4$ \\
Rel & $85.3\pm0.8$ & $82.5\pm0.8$ & $79.4\pm1.0$ & $73.7\pm0.2$ \\
Comp & $90.8\pm0.7$ & $90.1\pm0.5$ & $88.4\pm1.6$ & $82.4\pm0.5$ \\
\midrule
Comp $-$ Rel & $+5.5$ & $+7.6$ & $+9.0$ & $+8.7$ \\
\bottomrule
\end{tabular}
\end{table}

On Competitive inputs, Comp outperformed Rel and Irr at all lengths across the repeated
evaluations (Table~\ref{tab:rebuttal-length}). On each of the easier test environments,
accuracy differed by at most 0.6 percentage points across arms after averaging over
lengths. The retained advantage constrains explanations based on response length alone.
Each response still corresponds to its own context. Pairing an Irrelevant response with
a Competitive input can introduce mismatched passage references and omit discussion of
the competitors.

\subsection{Repeated decoding of the original RQ1 checkpoints}
\label{app:rebuttal-decoding}

We evaluated the three original RQ1 checkpoints in three additional independent decoding runs,
with identical evaluation settings across all three test environments and four context
lengths. Tables~\ref{tab:rebuttal-decoding} and~\ref{tab:rebuttal-decoding-envs} summarize
these runs. Across the 36 training-arm, test-environment, and length cells, the run-to-run
standard deviation was at most 1.8 points. For Irrelevant and Related test inputs, the
three arms differed by at most 1.3 points in each length-specific cell. These runs measure
sampling variation at fixed weights. Variation across training seeds remains unmeasured.

\begin{table}[!htbp]
\centering
\footnotesize
\setlength{\tabcolsep}{1.5pt}
\caption{Competitive-test accuracy (\%, mean $\pm$ standard deviation over three
additional decoding runs) for the original RQ1 checkpoints.}
\label{tab:rebuttal-decoding}
\begin{tabular}{@{}lrrrr@{}}
\toprule
Training arm & 8K & 16K & 32K & 64K \\
\midrule
Irr & $82.6\pm1.5$ & $81.5\pm0.4$ & $77.7\pm1.0$ & $72.2\pm1.7$ \\
Rel & $86.6\pm0.6$ & $84.6\pm1.2$ & $83.1\pm0.9$ & $79.2\pm0.8$ \\
Comp & $92.1\pm0.6$ & $91.4\pm1.8$ & $89.9\pm1.5$ & $85.7\pm0.8$ \\
\bottomrule
\end{tabular}
\end{table}

\begin{table}[!htbp]

\centering
\footnotesize
\setlength{\tabcolsep}{1.5pt}
\caption{Accuracy (\%) averaged over 8K--64K and the same three decoding runs. Columns
denote test environments.}
\label{tab:rebuttal-decoding-envs}
\begin{tabular}{@{}lrrr@{}}
\toprule
Training arm & Irrelevant & Related & Competitive \\
\midrule
Irr & 93.5 & 88.6 & 78.5 \\
Rel & 93.1 & 88.6 & 83.4 \\
Comp & 93.2 & 88.8 & 89.8 \\
\bottomrule
\end{tabular}
\end{table}

\subsection{Competitor-derived errors and rejection language}
\label{app:rebuttal-errors}

On Competitive inputs from 8K to 64K, we count an RQ1 prediction as a competitor-derived
error when it is incorrect, appears verbatim in a Competitive passage, and appears in
no gold passage. This rule can miss paraphrased competitor-derived errors. Relative to
Related training, Competitive training reduces the measured rate by 4.5--6.9 points
across the three models (question-clustered paired bootstrap, all $p<0.001$).
The reductions represent 77--92\% of the corresponding accuracy gains. The measured
rates capture where the final answer appears in the input.

\begin{table}[!htbp]

\centering
\footnotesize
\setlength{\tabcolsep}{1.5pt}
\caption{Competitor-derived error rates (\%) on Competitive inputs, pooled over
8K--64K. The lower panel gives the reported Comp--Rel differences and 95\%
confidence intervals in percentage points.}
\label{tab:rebuttal-errors}
\begin{tabular}{@{}lrrrr@{}}
\toprule
Base model & Untrained & Irr & Rel & Comp \\
\midrule
Qwen3-4B-Instruct & 27.3 & 14.5 & 8.6 & 4.1 \\
Qwen3-4B-Thinking & 23.2 & 16.0 & 10.4 & 5.5 \\
Llama-3.1-8B-Instruct & 27.0 & 16.8 & 9.3 & 2.5 \\
\midrule
Base model & \multicolumn{4}{l@{}}{Comp $-$ Rel [95\% CI]} \\
\midrule
Qwen3-4B-Instruct & \multicolumn{4}{l@{}}{$-4.5$ [$-5.8$, $-3.3$]} \\
Qwen3-4B-Thinking & \multicolumn{4}{l@{}}{$-4.9$ [$-6.3$, $-3.7$]} \\
Llama-3.1-8B-Instruct & \multicolumn{4}{l@{}}{$-6.9$ [$-8.5$, $-5.3$]} \\
\bottomrule
\end{tabular}
\end{table}

We also applied a shared keyword detector to the RQ1 generations, looking for expressions
such as \emph{misleading}, \emph{distractor}, \emph{decoy}, \emph{red herring},
\emph{contradicts}, and \emph{conflicts with}. Competitive-trained models used such
language in 88.0--91.5\% of Competitive-test responses, compared with 3.4--16.9\%
for the other arms (Table~\ref{tab:rebuttal-rejection}). Keyword matches measure explicit
wording and may reflect response style.

\begin{table}[!htbp]

\centering
\footnotesize
\setlength{\tabcolsep}{1.5pt}
\caption{Competitive-test responses containing explicit rejection language (\%).
Columns denote training arms.}
\label{tab:rebuttal-rejection}
\begin{tabular}{@{}lrrr@{}}
\toprule
Base model & Irr & Rel & Comp \\
\midrule
Qwen3-4B-Instruct & 6.2 & 11.3 & 89.5 \\
Qwen3-4B-Thinking & 9.1 & 16.9 & 88.0 \\
Llama-3.1-8B-Instruct & 3.4 & 10.5 & 91.5 \\
\bottomrule
\end{tabular}
\end{table}

\AddToHookNext{shipout/after}{\balance}
\subsection{Diagnostic and Competitive training with Qwen3-30B-A3B}
\label{app:rebuttal-large}

We extended the controlled diagnostic and Competitive training to
Qwen3-30B-A3B-Instruct-2507, a mixture-of-experts model with 30.5B total and 3.3B active
parameters. We used the same benchmark, Competitive training set, and
training recipe without retuning the hyperparameters. Accuracies are averaged over three
independent decoding runs.

\begin{table}[H]

\centering
\footnotesize
\setlength{\tabcolsep}{1.5pt}
\caption{Qwen3-30B-A3B-Instruct-2507 accuracy (\%, mean across three decoding runs).
The lower panel gives gains over the untrained model in percentage points. The $\Delta_{\mathrm{EC}}$ rows report Competitive minus Related
accuracy for the same checkpoint.}
\label{tab:rebuttal-large}
\begin{tabular}{@{}lrrrr@{}}
\toprule
Test env. & 8K & 16K & 32K & 64K \\
\midrule
\multicolumn{5}{@{}l}{\emph{Untrained}} \\
Irrelevant & 87.9 & 82.9 & 78.4 & 70.2 \\
Related & 81.2 & 76.7 & 72.4 & 66.8 \\
Competitive & 69.1 & 60.0 & 51.2 & 43.8 \\
$\Delta_{\mathrm{EC}}$ & $-12.1$ & $-16.7$ & $-21.2$ & $-22.9$ \\
\midrule
\multicolumn{5}{@{}l}{\emph{Competitive-trained}} \\
Irrelevant & 95.2 & 92.7 & 91.6 & 88.2 \\
Related & 90.3 & 89.1 & 86.3 & 83.7 \\
Competitive & 89.7 & 89.7 & 87.9 & 84.9 \\
$\Delta_{\mathrm{EC}}$ & $-0.6$ & $+0.6$ & $+1.6$ & $+1.2$ \\
\midrule
\multicolumn{5}{@{}l}{\emph{Gain from training (percentage points)}} \\
Irrelevant & $+7.3$ & $+9.8$ & $+13.1$ & $+17.9$ \\
Related & $+9.1$ & $+12.4$ & $+13.9$ & $+16.9$ \\
Competitive & $+20.6$ & $+29.7$ & $+36.7$ & $+41.1$ \\
\bottomrule
\end{tabular}
\end{table}

The untrained model loses 12.1--22.9 points when Related passages are replaced by
Competitive passages. Competitive training improves contested-input accuracy by
20.6--41.1 points and brings the Competitive--Related gap to within 1.6 points of zero
(Table~\ref{tab:rebuttal-large}). This experiment benchmarks one training recipe at
this scale.

\subsection{Paired uncertainty estimates for the fixed-budget comparison}
\label{app:rebuttal-budget}

For the original RQ4 Competitive-test differences averaged over lengths, we used
10,000 paired bootstrap resamples, holding together the
four lengths and all compared arms for each question. A paired permutation test
provides the $p$-values. The intervals quantify question-level evaluation uncertainty
for the observed checkpoints.

\begin{table}[H]
\centering
\footnotesize
\setlength{\tabcolsep}{1.5pt}
\caption{Paired fixed-budget differences on Competitive inputs. Gains and confidence
intervals are in percentage points.}
\label{tab:rebuttal-budget}
\begin{tabular}{@{}lrrr@{}}
\toprule
Comparison & Gain & 95\% CI & $p$-value \\
\midrule
Comp $-$ Mix & $+2.3$ & [$+1.1$, $+3.5$] & $<0.001$ \\
Comp $-$ Rel & $+5.6$ & [$+4.0$, $+7.3$] & $<0.001$ \\
Comp $-$ Irr & $+7.6$ & [$+5.8$, $+9.5$] & $<0.001$ \\
\bottomrule
\end{tabular}
\end{table}

All arms share 5,276 question--length units, 15,828 rows, and 494 optimizer steps.
Comp, Rel, and Irr repeat rows threefold. Mix sees three distinct rows per unit, so
the Comp--Mix contrast changes both repetition and the mix of environments.

%% file: sections/appendix_prompts.tex
\newenvironment{promptfigure}
  {\par\noindent\begin{minipage}{\linewidth}\captionsetup{type=figure,skip=2pt}}
  {\end{minipage}\par\addvspace{5pt}}

\section{Production Prompts}
\label{app:prompts}

Figures~\ref{fig:prompt-anchor}--\ref{fig:prompt-gate2} reproduce the prompts actually
used to build the artifacts. Long runs of worked examples are elided at the marked
points; the elided material is further instances of the rule stated immediately above it,
never an additional rule. Template slots appear as \{\textit{name}\}. The same five
prompts build the benchmark and the training data; only the serving model differs
(Table~\ref{tab:pipeline-separation}).

\begin{promptfigure}
\begin{tcolorbox}[promptstyle, title=Stage 1 --- Anchor Extraction]
\textbf{System:} You are a key information extractor. Return only valid JSON.
\vspace{2pt}

You are a key information extractor.
\vspace{2pt}

\verb|### Extraction rules|
\vspace{2pt}

Decompose the question into the key information points that any valid answer path must
satisfy: entity identity, relation direction and role, temporal constraints, and
comparison conditions. Each point should be a short noun or verb phrase lifted from the
question. Do not answer the question.
\vspace{2pt}

\textit{[... extraction rules and worked examples elided ...]}
\vspace{2pt}

\verb|### Output format|\\
\verb|{"key_information": ["...", "..."]}|
\vspace{2pt}

Question:\\
\{question\}
\end{tcolorbox}
\caption{Anchor extraction. The question is decomposed into the constraints an answer
path must satisfy; these are the units that the next stage perturbs. A finer-grained
variant of this prompt is invoked when the first pass returns fewer than three anchors.}
\label{fig:prompt-anchor}
\end{promptfigure}

\begin{promptfigure}
\begin{tcolorbox}[promptstyle, title=Stage 2 --- Anchor Mutation (principles)]
\textbf{System:} You are a question mutation generator. Return only valid JSON.
\vspace{2pt}

You will be given: (1)~an original question; (2)~the key information points extracted
from the question; (3)~one key information point selected for mutation. Your task is to
modify the selected key information point in several different ways and construct new
questions. The purpose is to create questions similar in structure to the original but
with meaningfully different information requirements. Do NOT simply paraphrase.
\vspace{2pt}

\verb|### Mutation principles|
\begin{enumerate}[nosep,itemsep=1pt]
\item \textbf{Make a real semantic change.}\quad
\textit{Bad:} ``song written by Jimmy Webb'' $\rightarrow$ ``a song that was written by
Jimmy Webb'' (paraphrase).\quad
\textit{Good:} $\rightarrow$ ``song performed by Jimmy Webb''; $\rightarrow$ ``song
written by Johnny Cash''.
\item \textbf{The mutation must be INCOMPATIBLE with the original, not narrower and not
broader.} Whatever satisfies the mutated information must NOT also satisfy the original.\quad
\textit{Bad (narrower):} $\rightarrow$ ``song written by Jimmy Webb in the 1970s''.\quad
\textit{Bad (broader):} $\rightarrow$ ``work written by Jimmy Webb''.\quad
\textit{Good:} $\rightarrow$ ``song written by Johnny Cash''.
\item \textbf{Never mutate by moving the same fact in TIME.} A passage cannot say ``the
team X used to play for'' without first settling which team that is, and it will then
state that team's present-day properties --- exactly the facts the original question runs
through. The mutation looks like a change but leaves the whole chain intact.\quad
\textit{Bad:} ``the NHL team Chris Summers plays for'' $\rightarrow$ ``\ldots used to
play for''.\quad \textit{Good:} $\rightarrow$ ``the NHL team Chris Summers coaches''.\quad
\textit{The test:} could one and the same entity satisfy BOTH the original and your
mutation? If yes at a different time, it is a time shift --- reject it. It must be
impossible at any time.
\item \textbf{Never mutate by negating or denying the original.} A passage cannot show
that something ``rejected the label of an indie pop band'' without first showing that it
looks like one --- which answers the original question anyway.
\item Keep the mutation natural; preserve the question structure; generate diverse
mutations; avoid near-identical or meaningless mutations.
\item The mutated question need not be factually true; it must be ANSWERABLE by a single
self-contained passage. Do not answer either question.
\item[15.] \textbf{If the question compares two named things} (``A or B''), do NOT replace
exactly one of them. Replacing only one leaves the other real entity in place, and a
passage answering the new question must invent a value for it --- a birth year, a date, a
rank. If that invented value falls on the wrong side of the comparison, it flips the
original answer. Instead, change what is being compared, or replace both names.
\end{enumerate}
\vspace{2pt}

\textit{[... principles 5--14 condensed above; four worked examples elided ...]}
\end{tcolorbox}
\caption{Anchor mutation, principles. The operative requirement is mutual
incompatibility: the mutated constraint must be unsatisfiable by anything that satisfies
the original. Principles 3, 4 and 15 encode the three failure modes that most often
produce a passage which leaves the original reasoning chain intact --- time shifts,
negations, and half-replaced comparisons.}
\label{fig:prompt-mutate-a}
\end{promptfigure}

\begin{promptfigure}
\begin{tcolorbox}[promptstyle, title=Stage 2 --- Anchor Mutation (output and self-check)]
\verb|### Output requirements|
\vspace{2pt}

Generate \{n\} different mutations. Return only valid JSON:
\vspace{2pt}

\verb|{"selected_key_information": "...",|\\
\verb| "mutations": [{"mutated_key_information": "...",|\\
\verb|                "new_question": "..."}]}|
\vspace{2pt}

Before returning each mutation, check:
\begin{itemize}[nosep,itemsep=2pt]
\item Is the meaning genuinely different from the original?
\item Is it INCOMPATIBLE --- neither narrower, broader, a negation, nor the same relation
shifted in time?
\item Could one entity satisfy both the original and your mutation at different times? If
so, reject it.
\item Is the mutated phrase natural and the new question grammatical?
\item Could one short self-contained passage answer the new question completely?
\end{itemize}
If not, discard that mutation and generate another one.
\vspace{2pt}

\verb|### Your task|\\
Original question: \{question\}\\
Key information: \{anchors\}\\
Selected key information: \{selected\}
\end{tcolorbox}
\caption{Anchor mutation, output contract. The self-check restates the incompatibility
criterion as a checklist the model applies before emitting each candidate. Two anchors
are mutated independently and paired by the pipeline, so the writing model in
Figure~\ref{fig:prompt-gen} never chooses what is perturbed.}
\label{fig:prompt-mutate-b}
\end{promptfigure}

\begin{promptfigure}
\begin{tcolorbox}[promptstyle, title=Stage 3 --- Competitor Passage Generation]
You will edit a question, then write a short fictional passage that answers the edited
question.
\vspace{2pt}

\textbf{STEP 1 --- WRITE A NEW QUESTION}
\vspace{2pt}

Original question: \{question\}
\vspace{2pt}

Two things about it should come out different. Use these as your guide:\\
\hspace*{1em}1.\ ``\{sel\_a\}'' $\rightarrow$ ``\{mut\_a\}''\\
\hspace*{1em}2.\ ``\{sel\_b\}'' $\rightarrow$ ``\{mut\_b\}''
\vspace{2pt}

Write ONE new question that carries both of those changes and that is a grammatical,
natural question a person could actually ask. Keep everything else as close to the
original as you can. The two phrases above are guidance, not text to paste in; reword
just enough to make the question legal, keeping the point of the change.
\vspace{2pt}

\textbf{STEP 2 --- WRITE A PASSAGE THAT ANSWERS YOUR EDITED QUESTION}
\vspace{2pt}

Write one short \{genre\}. It is entirely fiction --- invent every person, place,
organisation, work, date and number in it. If a name in the question looks familiar,
ignore everything you know about it and invent your own facts.
\vspace{2pt}

SET IT IN THIS WORLD: \{theme\_group\} --- \{theme\}. Everything in the passage belongs to
that world. Do not relocate it to the real world.
\vspace{2pt}

A reader who has only your passage must be able to answer YOUR EDITED QUESTION from it
--- every condition that question states must be visibly satisfied by something in the
passage, and the passage must state the value it asks for.
\vspace{2pt}

\textbf{AND IT MUST CONTAIN NOTHING BEYOND THAT.} Do not add facts your edited question
did not ask for. Do not describe a second person, work or organisation that could also be
an answer. Do not hedge, compare, or tell the reader what the passage is not about.
\vspace{2pt}

NAMES OF PEOPLE --- use only these names, spelled exactly like this, one per person:
\{names\}. Do not invent any other person's name. \{forbidden\_block\}
\vspace{2pt}

Six or seven sentences. Plain narration. No notes to the reader, no labels, no closing
summary. TITLE: give it the kind of title a real reference entry would carry --- the name
of the thing the entry is about. Never use the name of the format as the title.
\vspace{2pt}

Return one JSON object only:\\
\verb|{"new_question":"...","title":"...","text":"...",|\\
\verb| "people":["each person's full name, exactly as written"]}|
\end{tcolorbox}
\caption{Competitor passage generation. \{forbidden\_block\} lists strings that would leak
the gold answer and is empty when there are none; \{genre\} is drawn from a pool of
reference-entry formats and \{theme\_group\}/\{theme\} from a pool of 55 fictional
settings. Forcing a transparently fictional world is what keeps the generator from
drifting back onto the real entities the original question runs through, while the
supplied name list prevents it from reusing a real person as the competing subject.}
\label{fig:prompt-gen}
\end{promptfigure}

\begin{promptfigure}
\begin{tcolorbox}[promptstyle, title=Gate 1 --- Second-Answer Judgement]
\textbf{System:} You check whether one passage, added to a question's context, would give
that question a second defensible answer. Return one JSON object only.
\vspace{2pt}

\verb|QUESTION|\\
\{question\}
\vspace{2pt}

\verb|PASSAGE|\\
\{title\}\\
\{text\}
\vspace{2pt}

\textbf{Q1.} Using ONLY this passage, can you name an entity that satisfies EVERY
condition stated in the question, and give the value the question asks for? An entity
satisfies a condition if the passage conveys it in ANY wording --- someone the passage
says ``played a role in X'' satisfies ``actor'' and ``starred in X'' even if those words
never appear.
\vspace{2pt}

\textbf{Q2.} If such an entity exists, name it and the value. If not, say which condition
of the question the passage's own subject fails --- quote the question's own words.
\vspace{2pt}

Return\\
\verb|{"second_answer_exists": true,|\\
\verb| "entity": "the entity that satisfies everything, or null",|\\
\verb| "value": "the value it holds, or null",|\\
\verb| "failed_condition": "the question's words it fails, or null",|\\
\verb| "reason": "one sentence"}|
\end{tcolorbox}
\caption{Gate 1. The gold passages are deliberately withheld: shown the gold chain,
models tend to reason that the original path still works and therefore pass the
candidate, whereas the risk being screened is an \emph{added} path rather than a deleted
one. The ``ANY wording'' clause is required because a passage may express
\emph{starred in X} as \emph{his role as Deputy Hollings}.}
\label{fig:prompt-gate1}
\end{promptfigure}

\begin{promptfigure}
\begin{tcolorbox}[promptstyle, title=Gate 2 --- Answer-from-Passage Task]
\textbf{System:} You answer a question strictly from the text you are given. Never use
outside knowledge.
\vspace{2pt}

Please read the following text and answer the question below.
\vspace{2pt}

\verb|<text>|\\
\verb|Passage 1:|\\
\{title\}\\
\{text\}\\
\verb|</text>|
\vspace{2pt}

\{question\}
\vspace{2pt}

Answer ONLY from the text above.
\begin{itemize}[nosep,itemsep=2pt]
\item Do not use anything you know about these names, works, places or people from
outside the text.
\item Do not guess, and do not fill a gap with what is usually true. If the text states a
fact that merely makes an answer plausible, that is not enough --- the text has to settle
it.
\item Being born somewhere is not the same as holding that nationality; working on
something is not the same as creating it; a date of one event is not the date of another.
Do not slide from one to the other.
\end{itemize}
\vspace{2pt}

If the text does not settle the question, reply exactly: \verb|I DON'T KNOW.|
\vspace{2pt}

Format your response as follows: ``Therefore, the answer is (insert answer here)''.
\end{tcolorbox}
\caption{Gate 2. This is the evaluation-time QA template with the context replaced by the
single candidate passage, so a candidate is screened under the same conditions in which
it will later be read. The \emph{safety} gate applies it with the original question and
requires both of two samples to abstain; the \emph{strength} gate applies it with the
edited question $q'$ and requires at least one of two samples to answer. The three
clarifications are the failure modes observed during development: importing outside
knowledge, filling gaps with defaults, and sliding between related-but-distinct relations.}
\label{fig:prompt-gate2}
\end{promptfigure}